\documentclass[11pt]{article}
\usepackage[final]{acl}
\usepackage{times}
\usepackage{latexsym}
\usepackage[T1]{fontenc}
\usepackage[utf8]{inputenc}
\usepackage{microtype}
\usepackage{inconsolata}
\usepackage{linguex}
\usepackage{url}
\usepackage{todonotes}
\usepackage{booktabs}
\usepackage{amsmath}
\usepackage{amsfonts}
\usepackage{amssymb}
\usepackage{multirow}
\usepackage{multicol}
\usepackage{tabularx}
\usepackage{longtable}
\usepackage{hyperref}
\usepackage[breakable,skins,listings]{tcolorbox}
\usepackage{xcolor}
\usepackage{booktabs}
\usepackage{longtable}
\usepackage{array}
\usepackage{ragged2e}

\newcommand{\feat}[1]{\texttt{#1}}
\newcommand{\winner}[1]{\textbf{\texttt{#1}}}
\newcolumntype{L}[1]{>{\RaggedRight\arraybackslash}p{#1}}
\newcolumntype{C}[1]{>{\Centering\arraybackslash}p{#1}}
\newcolumntype{R}[1]{>{\RaggedLeft\arraybackslash}p{#1}}

\definecolor{promptbg}{HTML}{F7F7F9}
\definecolor{promptborder}{HTML}{B8BDC7}
\definecolor{prompttitle}{HTML}{ECEEF2}

\newtcblisting{promptbox}[2][]{%
  enhanced,
  breakable,
  colback=promptbg,
  colframe=promptborder,
  colbacktitle=prompttitle,
  coltitle=black,
  fonttitle=\bfseries\small,
  title={#2},
  boxrule=.5pt,
  arc=2pt,
  left=1.5mm,
  right=1.5mm,
  top=1mm,
  bottom=1mm,
  before skip=7pt,
  after skip=7pt,
  listing only,
  listing options={
    basicstyle=\ttfamily\footnotesize,
    breaklines=true,
    breakatwhitespace=false,
    columns=fullflexible,
    keepspaces=true,
    showstringspaces=false
  },
  #1
}

\title{Sublanguage Alignment: A Linguistically-Grounded Evaluation Method \\ for Domain-Specific Text Generation}

\author{Justin Hofenbitzer$^1$, Jacqueline Lammert$^1$,\\ { \bf Bernhard Haller$^1$}, {\bf Martin Boeker$^1$} \& {\bf Diego Frassinelli$^2$} \\
$^1$Technical University of Munich, Institute for AI and Informatics in Medicine (AIIM),\\ Chair of Medical Informatics, TUM University Hospital, Germany\\
$^2$MaiNLP, Center for Information and Language Processing (CIS), LMU Munich, Germany\\
\hyperlink{mailto:justin.hofenbitzer@tum.de}{justin.hofenbitzer@tum.de}, \hyperlink{ mailto:frassinelli@cis.lmu.de}
{frassinelli@cis.lmu.de}}

\begin{document}
\maketitle
\begin{abstract}
Domain-specific generation requires models to reproduce not only content but also the linguistic structure of specialized discourse; an ability overlooked by existing evaluation approaches. To address this gap, we develop \mbox{\textit{sublanguage alignment}:} A linguistic evaluation method for quantifying the extent to which generated text preserves a target domain’s linguistic divergence from a shared, out-of-domain human reference corpus. We measure alignment through \mbox{\textit{univariate feature divergence},} testing the reproduction of domain-distinguishing linguistic features, and \textit{multivariate discriminability} as an exploratory analysis, testing the preservation of overall domain separation. Across regulatory biomedical documents from the \textit{European Medicines Agency} in nine European languages, authentic texts exhibit a robust, partly cross-lingually stable sublanguage signal. Applying our framework to 37 LLMs under two generation settings reveals systematic departures from this signal, highlighting the relevance of such an evaluation dimension, and raising concerns about the appropriateness of synthetic data generation, especially in high-stakes domains.
\end{abstract}

\section{Introduction}
Large language models (LLMs) have made it increasingly straightforward to generate synthetic corpora for specialized domains, including biomedicine \cite{yu2024large}. Established text-generation metrics primarily assess lexical overlap, semantic similarity, factual consistency, or general linguistic well-formedness \cite{zhou2023survey,becker2024text}, leaving aside the linguistic profile of domain-specific language. A synthetic corpus may therefore appear grammatically fluent and topically appropriate while remaining completely detached from the linguistic domain it is intended to model. Corpus-linguistic approaches based on linguistic features offer a complementary perspective by identifying linguistic differences between two text samples, such as a general reference corpus and a specialized corpus, or a real and a synthetic corpus \cite{moore2010intelligent, ganin2016domain, nieth2026how}. We propose \textit{sublanguage alignment}, a linguistically grounded, three-corpus evaluation design for domain-specific text generation. Sublanguage alignment acts as a methodological bridge between existing approaches.

\begin{figure}[t!]
    \centering
    \includegraphics[width=\linewidth]{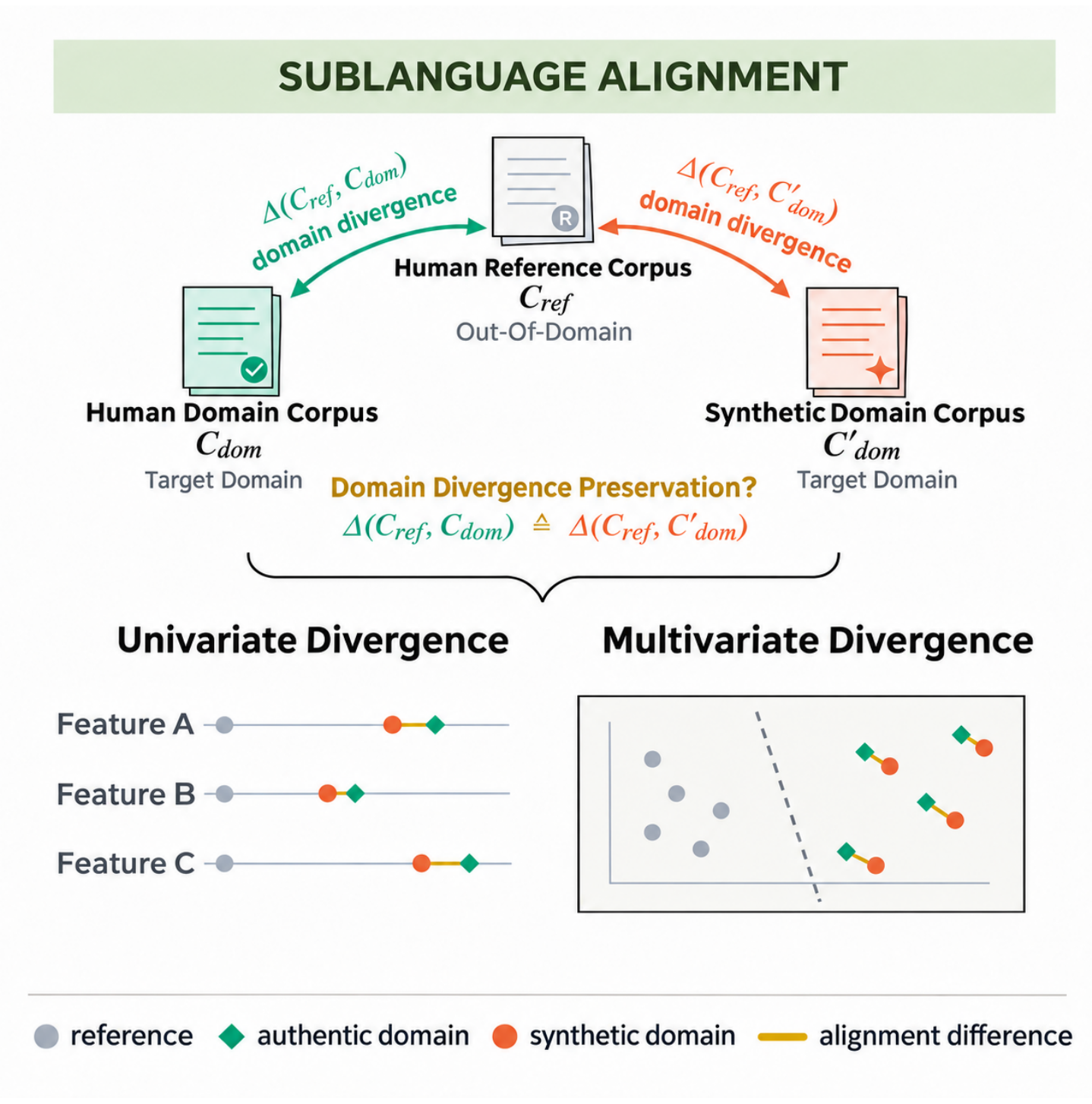}
    \caption{Schematic overview of \textit{sublanguage alignment}. The method first measures the linguistic divergence between an out-of-domain reference corpus and an authentic domain-specific corpus. It then assesses whether a synthetic domain-specific corpus reproduces this divergence using complementary univariate and multivariate feature-based analyses.}
    \label{fig:overview}
\end{figure}

We operationalize sublanguage alignment as \textit{domain-divergence preservation}: First, we empirically estimate the divergence between an authentic out-of-domain reference corpus and an authentic in-domain corpus in a shared linguistic feature space. We then replace the authentic in-domain corpus with synthetically generated text and assess whether the resulting contrast preserves the structure and magnitude of the authentic divergence (Figure~\ref{fig:overview}). Our framework combines complementary \textit{univariate} and \textit{multivariate} statistical analyses. The former assess whether synthetic text exhibits the individual features that distinguish authentic domain text, whereas the latter test whether the features altogether reproduce the overall discriminability of the authentic domain contrast. Importantly, sublanguage alignment is designed as method upon existing linguistic features. The extraction, classification, or identification of linguistic features from text is not covered. 

Our contributions are (1) the development of \textit{sublanguage alignment} as an interpretable, three-corpus framework for evaluating linguistic appropriateness through complementary feature-level and multivariate criteria, (2) an empirical evaluation of the two alignment perspectives using a human-based upper bound and a non-grammatical baseline model, and (3) a large-scale assessment of how reliably 37 LLMs preserve regulatory biomedical sublanguage distinctions across nine languages and two generation settings.

\section{Related Work}
\subsection{Sublanguage Properties}
\label{sec:rel-work:sublanguage}

The notion of \textit{sublanguage} describes a restricted variety within a natural language shaped by recurrent communicative purposes and specialized knowledge domains, such as medicine, law, or science \cite{harris1968mathematical,bross1972how,kittredge1982sublanguages,grishman1986discovery,friedman2002twoa,lippincott2010exploring}. Sublanguages are characterized by specialized terminology and recurrent lexical, and grammatical patterns \cite{lippincott2011exploring,doingharris2013document}. To identify such sublanguage-based variation, multi-dimensional analysis compares registers through co-occurring lexico-grammatical features \cite{biber1988variation,biber2013identifying}, whereas key feature analysis compares varieties through individual, functionally motivated features \cite{egbert2023key}. \textsc{SubCAT} examines properties such as lexical and morphological closure, over-represented words, and syntactic deviance \cite{temnikova2014sublanguage}. These approaches show that specialized varieties can be represented as interpretable corpus-level profiles.

Sublanguage characterization also relates to a growing body of literature showing that fluent synthetic text can differ systematically from human language. Generated corpora have been characterized by homogenization and reduced diversity \cite{wang2025quantifying,fitterer2025testing}, as well as exposing model- and generation-specific linguistic profiles differing from human-produced text \cite{sun2025idiosyncrasies,mcgovern2025your,tong2026seedprints}. Similar discrepancies have been observed in clinical text between LLM- and physician-authors including differences in tone and semantic fidelity \cite{barone2026can}. Consequently, surface fluency or topical appropriateness does not entail that a model has reproduced the linguistic regularities of a target sublanguage.

\subsection{Evaluation of Generated Text}
\label{sec:rel-work:evaluation}

Common evaluation metrics for generated text focus on individual outputs against paired references: Lexical metrics such as \textsc{Bleu} and \textsc{Rouge} measure \textit{n}-gram overlap \cite{papineni2001bleu,lin2004rouge}, while representation-based metrics such as \textsc{BERTScore} and \textsc{Bleurt} emphasize semantic correspondence \cite{zhang2019bertscore,sellam2020bleurt}. Other evaluation frameworks assess properties such as fluency, coherence, factuality, or task success through benchmarks, expert judgments, or LLM-based evaluators \cite{zhu2020gruen, warstadt2020blimp,honovich-etal-2022-true-evaluating,benabacha2023investigation,gao2025llm, jumelet2026multiblimp}.

Another line of work uses corpus-based evaluation approaches, e.g., for the comparison of two or more in-domain corpora: \textsc{Mauve} estimates divergence between the quantized representation spaces of two corpora \cite{pillutla2021mauve,pillutla2023mauve}, maximum mean discrepancy (MMD) compares kernel mean embeddings \cite{gretton2012kernel}, and classifier two-sample tests measure how accurately a model can distinguish samples from two distributions \cite{lopezpaz2017revisiting}. \citet{nieth2026how} propose a register-aware evaluation framework that compares human and LLM-generated in-domain corpora using MMD over a fixed set of lexico-grammatical features. 

Domain-adaptation research models contrasts between general- and target-domain language for data selection and representation learning. Cross-entropy difference methods score texts according to their relative probability under general- and target-domain language models \cite{moore2010intelligent}, while classifier-based approaches use domain discriminability as an indicator of distributional divergence \cite{ganin2016domain}. Together, these lines of work motivate corpus-level evaluation that is sensitive to linguistic variation, distributional quality, and domain context.

\section{Sublanguage Alignment}

We introduce \textit{sublanguage alignment}, a corpus-level methodology for evaluating generated domain-specific text. We define it as the extent to which generated text preserves the linguistic contrast observed between an out-of-domain reference corpus and an authentic target-domain corpus (Figure~\ref{fig:overview}). Let $C_{\mathrm{ref}}$ denote the out-of-domain reference corpus, $C_{\mathrm{dom}}$ the authentic target-domain corpus, and $C'_{\mathrm{dom}}$ the generated target-domain corpus. We first establish the contrast between $C_{\mathrm{ref}}$ and $C_{\mathrm{dom}}$, and then determine whether the contrast between $C_{\mathrm{ref}}$ and $C'_{\mathrm{dom}}$ reproduces it.  This methodology distinguishes our approach from existing ones: Unlike a direct two-sample comparison of authentic and generated domain text, as for example suggested by \citet{pillutla2021mauve, pillutla2023mauve, nieth2026how}, or the comparison of authentic samples from two distinct domains, as outlined by \citet{moore2010intelligent,ganin2016domain}, this three-corpus design evaluates whether the same linguistic properties distinguish both domain corpora from the same reference, whether they change in the same direction, and whether their joint discriminability is comparable. Hence, sublanguage alignment is, to our knowledge, the first evaluation method for generated text that specifically targets domain-specific language and offers a statistically grounded signal of sublanguage characteristics.

In our approach, corpora are represented through linguistic features and we assess alignment at two complementary levels: \textit{Univariate feature divergence} identifies the linguistic markers of the authentic domain contrast and measures their reproduction and direction in generated text, while \textit{multivariate domain discriminability} evaluates whether all features together reproduce the strength of the authentic domain discrimination. This separation disentangles domain divergence preservation at the single-feature and multi-feature levels.

\subsection{Univariate Feature Divergence}
\label{sec:univariate}
For each linguistic feature, we compare its distribution in $C_{\mathrm{ref}}$ with its corresponding distributions in $C_{\mathrm{dom}}$ and $C'_{\mathrm{dom}}$. In our implementation, we operationalize univariate divergence using three complementary measures computed on standardized linguistic features: \textit{Cohen's $d$} \cite{cohen1988}, which quantifies the standardized difference in means; the one-dimensional \textit{Wasserstein distance} (WD) \cite{kantorovich1960mathematical}, also known as the \textit{Earth Mover's Distance}, which quantifies displacement between empirical distributions; and the \textit{Jensen--Shannon divergence} (JSD) \cite{lin1991divergence}, a symmetric and bounded variant of the \textit{Kullback--Leibler divergence} \cite{kullback1951information}, which captures differences between estimated distributional densities. WD was computed directly from the empirical distributions, whereas JSD was estimated by evaluating kernel density estimates on a common 512-point grid and stabilizing and renormalizing the resulting density values to obtain discrete probability distributions. These measures were selected to capture complementary aspects of univariate divergence, namely shifts in \textit{central tendency}, \textit{distributional displacement}, and \textit{distributional shape}.

For each metric, the $C_{\mathrm{ref}}-C_{\mathrm{dom}}$ and $C_{\mathrm{ref}}-C'_{\mathrm{dom}}$ divergence scores are computed, converted to percentile ranks across features, and combined using normalized Borda aggregation \cite{arrow2012social}. This yields a composite divergence score and corresponding feature ranking for each contrast.\footnote{In Borda aggregation, each feature receives points according to its position in each metric-specific ranking, and these points are averaged such that features ranked consistently highly across metrics obtain the highest composite scores.} To incorporate statistical evidence for divergence, we permute the reference and target labels at the observation level. For each of $B=500$ permutations, the three divergence measures, their percentile ranks, and the resulting composite Borda scores are recomputed. The resulting \(p\)-values are adjusted within each contrast using the \textit{Benjamini--Hochberg} procedure \cite{benjamini1995controlling}, and features with an adjusted \(p\)-value of at most \(.05\) are considered to be  \textit{detected divergent}.

Alignment is then quantified by comparing authentic and synthetic texts feature by feature. \emph{Recall} is the proportion of features detected divergent between $C_{\mathrm{ref}}$ and $C_{\mathrm{dom}}$ that are also detected divergent between $C_{\mathrm{ref}}$ and $C'_{\mathrm{dom}}$. \emph{Direction agreement} is the proportion of these recovered features whose Cohen's $d$ has the same sign in both contrasts.

The particular divergence measures and aggregation strategy are design choices rather than fixed components of the framework. The central methodological contribution is the three-corpus contrast between $C_{\mathrm{ref}}$, $C_{\mathrm{dom}}$, and $C'_{\mathrm{dom}}$. Depending on the linguistic representation, dataset properties, and intended notion of similarity, alternative implementations may use fewer or additional divergence measures, different distributional distances, or alternative aggregation procedures. The present combination of Cohen's $d$, WD, JSD, and Borda aggregation therefore constitutes one operationalization of the general framework rather than a binding specification.

\subsection{Multivariate Domain Discrimination}
We complement the univariate alignment with a multivariate evaluation taking into account the entire distribution of features and acknowledging potential interactions. Random forest (RF) classifiers with 500 trees are trained on authentic data to distinguish \(C_{\mathrm{ref}}\) from \(C_{\mathrm{dom}}\). Each fitted classifier is then evaluated on both authentic test data and the corresponding contrast between \(C_{\mathrm{ref}}\) and \(C'_{\mathrm{dom}}\). Due to language- and model-specific feature spaces, we reuse the original RF trained on the authentic data only if the feature spaces are compatible within a comparison. If the feature spaces diverge between authentic and synthetic settings, another RF is trained on the authentic data using only the \textit{intersecting} feature space. The comparison therefore measures how well a multivariate decision boundary learned exclusively from authentic data transfers to synthetic data. Discriminability is quantified using balanced accuracy (\(\mathrm{acc}_{\mathrm{bal}}\)).

Multivariate sublanguage alignment is evaluated by assessing the \textit{paired RF contrast} $\Delta_{\mathrm{RF}}$, and the \textit{proportion of above-chance discriminability} $R_{\mathrm{RF}}$. The paired RF contrast is defined as the synthetic minus the authentic balanced accuracy \(\Delta_{\mathrm{RF}}=\mathrm{acc}_{\mathrm{bal}}(\mathrm{synth})-\mathrm{acc}_{\mathrm{bal}}(\mathrm{real}).\) Positive values indicate that the authentic decision boundary discriminates the synthetic contrast more strongly than the authentic contrast, potentially reflecting an exaggerated domain signal or systematic synthetic regularities. Negative values indicate weaker transfer to the synthetic contrast and thus attenuation or alteration of the authentic multivariate signal. Values close to zero indicate similar discriminability in the two evaluations. 

The second evaluation assessment, the proportion of above-chance discriminability is defined as: \(R_{\mathrm{RF}}=\frac{\mathrm{acc}_{\mathrm{bal}}(\mathrm{synth})-.5}{\mathrm{acc}_{\mathrm{bal}}(\mathrm{real})-.5}.\) Values of \(R_{\mathrm{RF}}\) close to one indicate similar above-chance discriminability, whereas values below or above one indicate attenuation or exaggeration, respectively.\footnote{Because this ratio becomes unstable when the performance of a RF trained on the authentic data approaches chance, it is used only when authentic balanced accuracy is clearly above \(.5\).}

\section{Experiment: Multilingual Biomedical Sublanguage Alignment}

In this experiment, we apply sublanguage alignment to two multilingual collections of \textit{general} and \textit{regulatory biomedical} text and synthetically generated biomedical samples from 37 generative language models (Figure~\ref{fig:feature-recovery})\footnote{See Table~\ref{tab:models_generation} in Appendix~\ref{appendix:models} for the complete list of models.}. We make all our code and analyses publicly available on GitHub (\url{https://github.com/Jhofenbitzer/sublanguage-alignment}) and Zenodo (\url{https://doi.org/10.5281/zenodo.21875590}).

\subsection{Material \& Procedure}
\paragraph{Corpora, Preprocessing, and Model Outputs}
As reference corpus, we selected 30k sentences from the \textsc{Leipzig Wortschatz} dataset \cite{goldhahn2012building}, covering 10k sentences of \textit{news}, \textit{web}, and \textit{wikipedia}, each. As target domain corpus, we randomly sampled 30k independent sentences from the \textsc{Opus Emea} corpus \cite{tiedemann2012parallela} consisting of official documents from the \textit{European Medicines Agency} (EMA). Thus, the assessed texts are mostly \textit{regulatory biomedical} texts stemming from study protocols or official guidelines. We refer to those texts as 'biomedical' in this paper. We selected only items consisting of at least three tokens and nothing more than one complete sentence. For both subsets we extracted text in Dutch, English, French, German, Italian, Polish, Romanian, Spanish, and Swedish. Overall, the general corpus had longer sentences ($17.01$ tokens per sentence; $4.5$M tokens) than the biomedical corpus ($14.08$ tokens per sentence; $3.8$M tokens).

For each sentence in both corpora, we extracted a shared set of 221 linguistic features using the \textit{Linguistic Feature Toolkit} (LFTK) \cite{lee2023lftk}. Crucially, the feature extraction tool is not part of the proposed method, it is a design choice for the sake of the conducted experiments. The sublanguage method is also applicable upon different sets of linguistic features. 
To control for baseline differences in feature distributions across languages while preserving domain contrasts within each language, we standardized each feature language-wise, using the mean and standard deviation computed jointly over both domains. Features were removed if they contained missing or non-finite values or exhibited near-zero variance.\footnote{This resulted in language-specific spaces (cf. Table~\ref{tab:bal-acc-wide} in Appendix~\ref{appendix:authentic-divergence:multi} for authentic language-specific feature sets.)} 

The synthetic biomedical corpora were generated by $37$ LLMs spanning different architectures, model sizes, and post-training targets, including general-purpose and biomedical-domain models. Each model was evaluated under two distinct generation settings: a text-completion setting and a prompt-based generation setting. For the text-completion setting, we truncated each sentence from the biomedical corpus to exactly the first third of its original length and instructed the model to complete the resulting prefix into one coherent biomedical sentence in the same language. The prompt specified the target language and required the output to consist of exactly one sentence, begin verbatim with the supplied prefix, preserve a domain-appropriate style, and end with a full stop. Generations that violated these instructions were excluded from the analyses. Because the model was conditioned on an authentic biomedical prefix, this setting provided substantial lexical, semantic, and stylistic information about the target sentence and can therefore be regarded as a higher-conditioning scenario. In the prompt-based setting, models were instructed to generate a sentence that could plausibly appear in official EMA documents in the specified language without a specific example.\footnote{Find the exact prompt used in each task in Appendix~\ref{appendix:prompt} and the hyperparameter and runtime details in Appendix~\ref{appendix:runtime}.} This setting therefore required the model to rely primarily on information encoded in its parameters and on the generic task instruction, representing a lower-conditioning scenario.

\paragraph{Reference Conditions for Calibration}
To establish reference conditions to calibrate the experimental results, we included a baseline and an upper-bound: A \textbf{unigram-based biomedical vocabulary sampler} acted as non-semantic baseline, and a separate set of \textbf{real sentences from the \textsc{Opus Emea} corpus} acted as independent human-written upper bound (3.8m tokens; mean sentence length: 14.06). The unigram sampler was trained on a distinct set of sentences drawn from the same corpus, making sure that none of them appeared in either the real or the upper-bound set, and sampled, for each language, single tokens based on their frequencies. Each prefix was completed by sampling twice as many tokens as the prefix contained. We hypothesize that beating the upper bound will be difficult for the assessed LLMs, while it should be remarkably easier to outperform the baseline. Similarly, we expect that the upper bound reference will receive better metrics than the baseline model.

\paragraph{Stability Assessment}
\label{sec:sampling}
We identified severe instruction-following issues with the assessed LLMs: Only six LLMs in the prompt-based setting produced the full target of 30k valid sentences per language, none in the completion-based setup. In particular, for six models in the completion setting, more than 80~\% of the generations had to be removed.\footnote{See Table~\ref{tab:models_generation} in Appendix~\ref{appendix:models} for a detailed overview.} \textit{LLaMmlein~1B} at the lower-end produced only $17,144$ out of 270k possible valid completions over all languages, and only $945$ out of maximally 30k items in Polish.

To assess the influence of unequal sample sizes for sublanguage alignment, we performed repeated balanced-sampling. For the univariate analysis, in each of 100 repetitions we sampled without replacement from every reference and target corpus in any language, using the smallest number of observations available in any model--language--domain combination (i.e., for \textit{LLaMmlein~1B} in Polish, we sampled $945$ items from the reference corpus in each repetition). We then recomputed the divergence measures and feature rankings and summarized their stability across repetitions. Overall, the feature rankings were highly correlated with the full-data rankings (prompt: $\overline\rho=.99$, completion: $\overline\rho=.98$) and the mean proportion of stable significant features also reached \(72.20~\%\) in the completion-based, and $91.99~\%$ in the prompt-based setting.

For the multivariate analysis, we performed 20 repeated balanced refits for every model--language combination. In each repetition, we first created a balanced authentic dataset by independently downsampling the authentic held-out and generated sets without replacement to the largest common number of available observations, guaranteeing balanced domains and identical evaluation sizes for both contrasts. We then split this sample, assigning 80~\% to training and retaining 20~\% for evaluation. Standardization parameters were estimated exclusively from the training portion and subsequently applied to both the held-out authentic data and the generated observations. Next, we fitted a new 200-tree RF to the authentic training data. Finally, we evaluated both sets using the same authentic forest and recomputed the paired RF contrast. 

Overall, the refits confirm the stability of our findings: the mean absolute difference between the full-data contrast and the median refit contrast was only $.005$ for completion-based outputs and $.013$ for prompt-based outputs.

\subsection{Univariate Sublanguage Alignment}
\label{sec:exp:univariate}
\paragraph{Authentic Biomedical Contrast}
In the authentic feature-divergence setting, we identified between 11 and 23 divergent linguistic features for every assessed language. The only exception was Dutch, for which no divergent features were detected after Benjamini--Hochberg correction, indicating that individual, non-interacting linguistic features did not provide a detectable differentiating signal between the examined Dutch domain samples. To improve linguistic interpretability, we formed per-language feature clusters by joining collinear features with pairwise \textit{Spearman} correlation $|\rho| > .8$. This resulted in three linguistic clusters for Romanian and up to eight for Spanish. For example, the six English clusters covered \textit{lexical diversity}, \textit{pronominal usage}, \textit{determiner usage} and \textit{diversity}, and \textit{function-word} and \textit{verb diversity}, with all constituent features showing higher values for general than biomedical text.

To examine whether authentic univariate domain-shift patterns recur across languages, we linked per-language feature clusters whose membership sets reached a Jaccard similarity of at least $.8$. The resulting cross-lingual meta-clusters primarily captured \textit{lexical properties}, particularly \textit{stop-word use} and \textit{lexical diversity}, with additional recurring patterns related to \textit{pronouns}, \textit{verbs}, and \textit{punctuation}.\footnote{Find all language-specific clusters and cross-lingual meta-clusters in Appendix~\ref{appendix:authentic-divergence}. Also, note that the results are influenced by the set of linguistic features provided by LFTK.}

Because sentence length itself differs systematically between domains and may contribute to these contrasts, we repeated the analysis after exact per-language length matching, retaining 198,869 general--biomedical sentence pairs. Effect sizes in the original and length-matched analyses remained strongly associated ($\rho=.82$), indicating that the observed divergence was not solely attributable to sentence length. However, the median absolute effect magnitude decreased by $42\%$, and the number of detected feature differences across languages decreased from 135 to 25. Pronoun-related differences were among the patterns that most consistently remained detectable after matching.

These results show that univariate linguistic divergence is observable in authentic general and biomedical text and that some patterns recur across languages, even when controling for sentence length.

\begin{figure*}[t!]
    \centering
    \includegraphics[width=\linewidth]{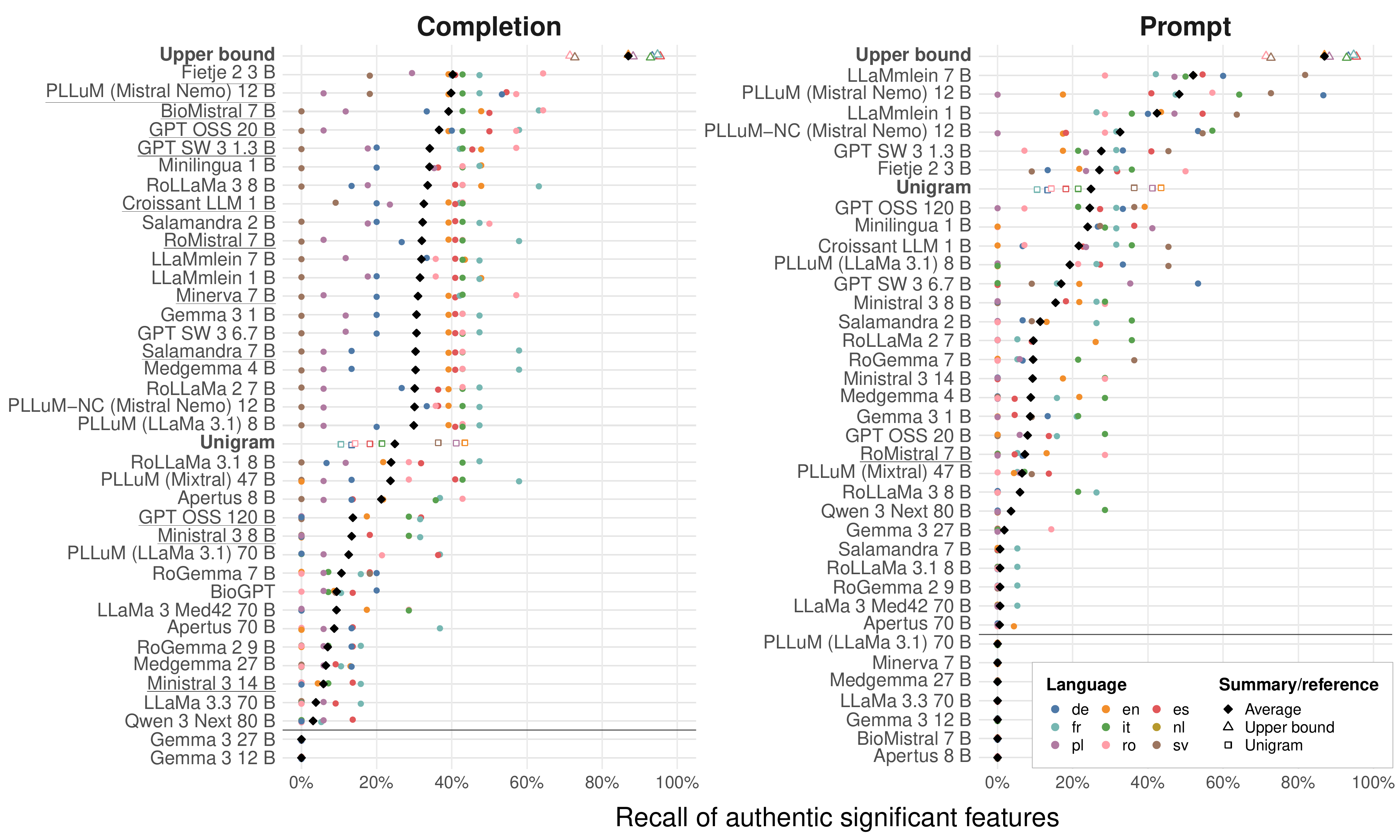}
    \caption{Reproduction of detected univariate features across model and reference conditions. Recall measures the proportion of features from the authentic corpora reproduced in each condition. The unigram sampler and the independent human sample provide non-semantic baseline and upper-bound calibrations, respectively. Models, which recovered less than one third of the original features in the stability assessment are displayed \underline{underlined}.}
    \label{fig:feature-recovery}
\end{figure*}

\paragraph{Calibration and Stability}
We applied the univariate feature divergence to the authentic biomedical data and did not detect a single diverging feature across all languages and models. The upper bound reproduced $86.97\%$ of divergent features, and the median correlation with the resulting Borda ranks was at $\rho=.99$. The unigram baseline had a recall of $24.85~\%$ and a correlation of $\rho=.48$. Both, upper bound and baseline were in perfect directionality agreement with the authentic results. On average $91.99~\%$ and $72.20~\%$ of the features in the prompt and completion-based settings were found to be stable and we observed an even higher agreement when it comes to Borda ranking with $99.98~\%$ for prompt-based and $98.73~\%$ for completion-based generations. In total, 12 completion-based and one prompt-based model recovered less than two third of the original significant features (Figure~\ref{fig:feature-recovery}).

\paragraph{Model Alignment Results}
The overall recall of significant features across both generation settings ($17.63\%$) was lower than that of the non-grammatical unigram sampler ($24.85\%$), with a higher mean recall for completion-based ($22.90\%$) than for prompt-based generations ($12.36\%$). Supposedly, this may reflect the amount of information the models were presented with. Figure~\ref{fig:feature-recovery} shows the mean reproduction rate per model and language and indicates the superior performance of the independent human upper bound. The highest model-specific recall was observed for \textit{LLaMmlein~7B} in the prompt-based setting ($52.03\%$). Zero recall was considerably more frequent under prompting: seven prompt-based models reproduced none of the detected features, compared with two completion-based models. \textit{Gemma~3~12B} had zero recall in both settings.

When a feature was recovered, its direction of association generally agreed with that observed in the authentic data. Direction agreement was perfect for all but 13 model--setting combinations. No direction agreement was observed for \textit{Ministral~3~(8B~\&~14B)}, \textit{LLaMA~3~Med42~(70B)}, \textit{Qwen~3~Next~(80B)}, \textit{Gemma~3~(27B)}, and \textit{Apertus~(70B)}, all in the prompt-based setting.
Sixteen models in the completion setting achieved recall between the unigram baseline and the independent human upper bound, of which 11 were classified as stable. Six prompt-based models fell within the same interval, all of which also did so in the completion setting: \textit{LLaMmlein~7B}, \textit{PLLuM~(Mistral~Nemo)~12B}, \textit{LLaMmlein~1B}, \textit{{Fietje~2~(3B)}}, \textit{GPT~SW~3~1.3B}, and \textit{{PLLuM~NC~(Mistral~Nemo)~12B}}.

To test whether the unigram sampler's advantage was restricted to overt lexical-frequency and diversity features, we repeated the analysis using features classified as syntactic by LFTK. Mean recall remained substantially lower for the LLMs ($4.76\%$) than for the unigram baseline ($16.67\%$). After additionally excluding part-of-speech counts, mean recall decreased to $3.03\%$ for the LLMs, whereas the unigram baseline reached $25.00\%$. Thus, the baseline advantage is not confined to the explicit frequency and diversity features considered in the main analysis.

\subsection{Multivariate Sublanguage Alignment}

\paragraph{Authentic Biomedical Contrast}
To establish that the authentic domain contrast is also detectable from the combination of all features, we evaluated RF classifiers in four complementary settings: \textit{within-language}, \textit{multilingual pooled}, \textit{leave-one-language-out (LOLO)}, and \textit{pairwise cross-lingual transfer}. Within-language balanced accuracy ranged from $.85$ for Polish to $.88$ for Swedish, while a pooled classifier based on the 142 features shared across all languages achieved $.86$. Performance decreased when generalizing to unseen languages, but remained clearly above chance, ranging from $.73$ for Romanian to $.80$ for Swedish in the LOLO setting. Pairwise cross-lingual transfer produced balanced accuracies between $.70$ and $.80$.\footnote{Complete per-language results, fold-level variation, and source--target transfer patterns are reported in Appendix~\ref{appendix:authentic-divergence:multi}.}

All settings resulted in a strong, above-chance multivariate distinction between general and biomedical corpora. The comparatively smaller LOLO and pairwise-transfer scores indicate that this distinction contains both cross-lingually shared and language-specific components, as seen in the univariate setting.

\paragraph{Calibration and Stability}
A within-language RF trained to distinguish authentic biomedical texts from the upper-bound samples achieved a mean balanced accuracy of $.500$, indicating that the two authentic biomedical corpora were not distinguishable. However, the upper-bound control did not behave as expected when each corpus was separately contrasted with the general reference corpus: Its paired RF contrast was $.044$, whereas the unigram baseline produced a contrast of only $.009$, substantially closer to the ideal value of zero. Since many different multivariate feature configurations may produce a similar discriminability, we conclude that domain-classification adherence does not imply linguistic similarity. While the multivariate analysis remains informative, e.g., about aggregate separability or exaggerations and attenuation tendencies, this calibration finding supports treating it as an exploratory dimension of the analysis only. We keep the univariate feature recovery outlined in Sections~\ref{sec:univariate}~and~\ref{sec:exp:univariate} as the primary analysis layer. 

Mean differences between refitted and original balanced accuracies were $.005$ for completions and $.010$ for prompts, demonstrating numerical stability despite this limitation in calibration.

\paragraph{Model Alignment Results}
For the multivariate analysis, we evaluate only the within-language RF comparisons, as these represent the standard configuration for downstream use of the method. In light of the calibration results, paired RF contrasts are interpreted descriptively acknowledging that the results may not reproduce linguistic profiles.

\begin{figure*}[t!]
\centering
\includegraphics[width=\linewidth]{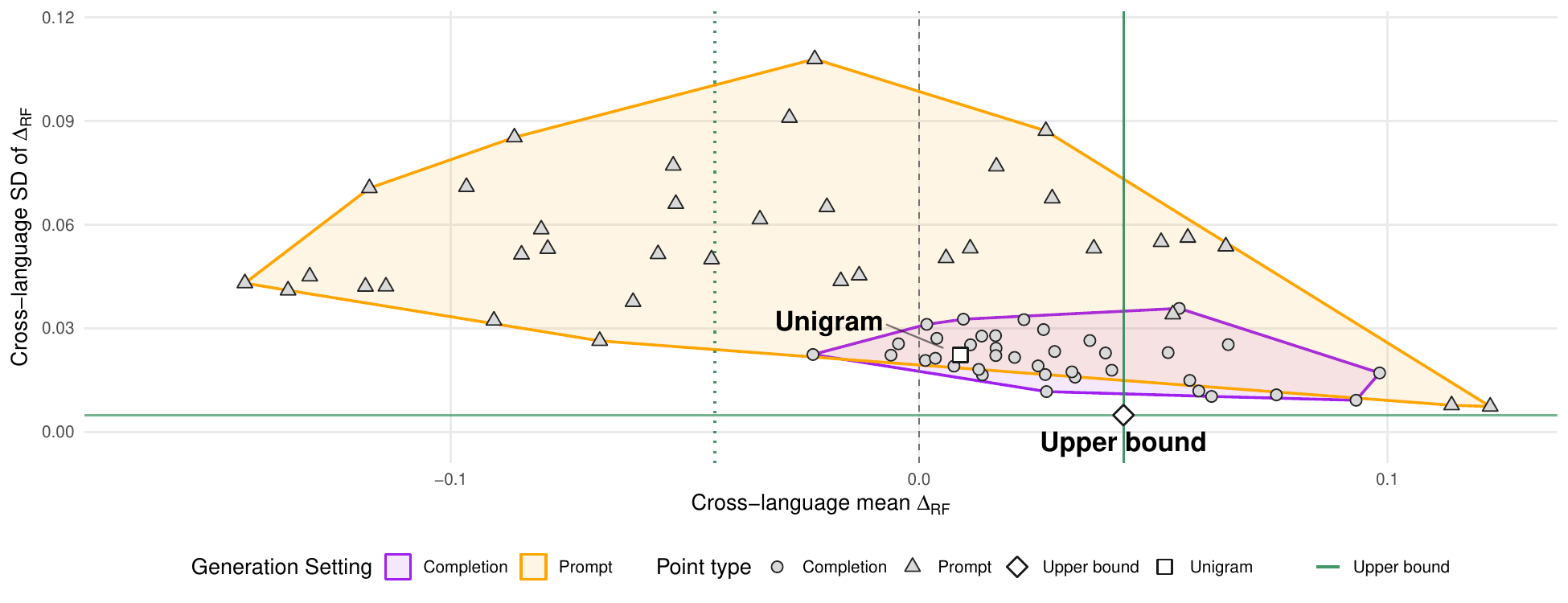}
\caption{Distribution of model-level within-language mean paired RF contrasts (\(\Delta_{\mathrm{RF}}\)) and their cross-lingual standard deviations. The orange and purple polygons enclose the prompt- and completion-based results, respectively. Solid green lines mark the upper-bound result, while the two green horizontal lines delimit a tolerance band defined by its absolute paired RF contrast.}
\label{fig:multi-scatter}
\end{figure*}

Completion-based outputs reproduced the authentic discrimination strength more closely than prompt-based outputs. Across all model--language comparisons, the mean absolute paired contrast was $\overline{|\Delta_{\mathrm{RF}}|}=.036$ for completions and $.081$ for prompts. Figure~\ref{fig:multi-scatter} shows that completions had a small positive ($.028$), whereas prompt-based results had a negative contrast ($-.032$), and the latter were more widely dispersed across languages than those in the completion setting. Using the observed upper-bound deviation as a descriptive tolerance band, 28 completion models ($75.68~\%$) and 12 prompt models ($32.43~\%$) had mean paired contrasts within $[-.044,.044]$. 

The completion conditions with the smallest mean absolute differences from authentic performance included \textit{Apertus~8B}, \textit{PLLuM~(Mistral~Nemo)~12B}, \textit{GPT-OSS~20B}, \textit{RoMistral~7B}, and \textit{BioMistral~7B}, with differences ranging from $.0160$ to $.0170$. Completion-based generation was not uniformly aligned, however: \textit{LLaMmlein~1B} and \textit{Minilingua~1B} produced stronger synthetic than authentic discrimination in every language, with mean contrasts of $.098$ and $.093$, respectively.

Several models in the prompt condition exhibited large and systematic departures. \textit{PLLuM~(LLaMa~3.1)~8B}, \textit{Salamandra~2B}, and \textit{PLLuM~(Mistral~Nemo)~12B} showed the strongest average attenuation, with mean contrasts of $-.144$, $-.135$, and $-.130$, respectively. Conversely, \textit{Ministral~3~8B} and \textit{Ministral~3~14B} produced stronger synthetic discrimination in all nine languages, with mean contrasts of $.122$ and $.114$.

The mean ratio of synthetic to authentic above-chance discriminability showed a similar pattern: completions slightly exaggerated the authentic distinction ($\overline{R_{\mathrm{RF}}}=1.078$), whereas prompts attenuated it more substantially ($.911$).

\subsection{Discussion}
The authentic corpora exhibit a robust biomedical sublanguage contrast with both language-specific and cross-lingually recurring components. Although Dutch showed no statistically supported univariate features, its above-chance multivariate classification indicates that its domain distinction may be distributed across joint feature configurations rather than absent altogether. Generated texts reproduced the authentic contrast only partially. Univariate recovery remained below the upper bound, with even the best condition recovering only $52.03~\%$ of authentic features. Completions consistently outperformed prompt-based generations, while the generally correct direction of recovered effects suggests that LLMs captured the orientation of biomedical sublanguage differences more reliably than their full feature profile.

The multivariate results provide a complementary view of this pattern. Completion-based corpora reproduced the aggregate strength of authentic domain discrimination more closely and consistently than prompt-based corpora. On average, completions slightly exaggerated the biomedical contrast, whereas prompts attenuated it, although individual models showed systematic departures in both directions. This difference is consistent with the generation settings: completion-based generation is conditioned more directly on authentic texts, whereas prompt-based generation requires models to construct domain text from instructions alone.

Importantly, the multivariate upper-bound control did not provide the expected calibration. Its paired RF contrast was farther from zero than that of the unigram baseline, despite the latter failing to reproduce the authentic feature-level profile. Comparable classification performance can therefore arise from substantially different linguistic configurations. Accordingly, the univariate analysis provides the more direct and interpretable assessment of sublanguage fidelity and should be seen as the primary analysis layer. The multivariate analysis remains valuable as a diagnostic of, e.g., the overall amplification or attenuation of domain separability. Overall, the results identify completion-based generation as yielding the strongest, though still incomplete, alignment and support a univariate evaluation supplemented by multivariate diagnostics.

\section{Conclusion}
\textit{Sublanguage alignment} extends corpus-based accounts of sublanguage variation \cite{biber1988variation,egbert2023key,temnikova2014sublanguage} to the evaluation of generated text. Rather than measuring direct similarity between authentic and synthetic distributions \cite{pillutla2021mauve,lopezpaz2017revisiting}, our method tests whether generation preserves an interpretable out-of-domain to domain contrast. This approach complements factuality and task-based evaluation of generated text with an interpretable assessment of sublanguage adequacy. Crucially, the calibration results establish a hierarchy between the two analysis layers: The authentic upper-bound control calibrated the univariate analysis as expected, but not the multivariate contrast. The unigram baseline was closer to the ideal value of zero despite failing to reproduce the authentic feature profile. Univariate feature recovery therefore provides the primary and more interpretable evidence of linguistic fidelity, while multivariate analysis remains a useful diagnostic of the amplification or attenuation of aggregate discriminability. 

The experimental results show that sublanguage alignment represents a relevant evaluation dimension as current LLMs struggle to preserve domain divergence. On average, LLM outputs reproduced fewer of the features that distinguish EMA documents from general text than a sampler drawing biomedical words by frequency alone ($17.63$~\% vs. $24.85$~\% recall). This finding parallels evidence that synthetic clinical texts can be coherent and terminology-appropriate while still exhibiting register shifts \cite{sharoff2026almost}. We also saw that completion-based generation was more aligned and cross-lingually consistent than prompting, reinforcing that structured prompting might be a helpful strategy to increase alignment \cite{yun2025price}. In practice, sublanguage alignment can serve as a screening step before synthetic text is used as domain data, with the unigram baseline and the human upper bound as reference points for interpreting a generator's recall. 

Future work should test whether other multivariate approaches, such as maximum mean discrepancy, align more closely to the true linguistic contrast between sublanguages, and how the method generalizes to other biomedical genres, specialized domains, languages, and document-level generation. Because the framework separates measurement from generation, alignment could also serve as a feedback signal for prompting or fine-tuning domain-specific generators.
\newpage
\section{Limitations}
First, the framework operationalizes sublanguage alignment through a selected set of measurable linguistic characteristics. Although these characteristics provide complementary and interpretable perspectives, they cannot capture every lexical, syntactic, semantic, pragmatic, and discourse-level property that constitutes a sublanguage. In particular, the framework is not currently integrated with semantic or factuality-based evaluation and has not been validated against human judgments. Sublanguage alignment as defined by this paper therefore does not necessarily imply factual correctness, preservation of meaning, or usefulness in downstream applications. 

Second, because features are computed at the sentence level, some measures, notably type--token ratios and per-sentence occurrence rates, are sensitive to sentence length. Given differences in sentence-length distributions between the corpora, part of the observed feature divergence may therefore reflect length variation rather than independent differences in lexical diversity or feature prevalence. Our length-matched analysis confirms that this is a factor: Although effect sizes remained strongly associated with those of the unmatched analysis ($\rho=.82$), median effect magnitude decreased by $42\%$ and the number of detected feature differences across languages decreased from 135 to 25. Sentence length may itself constitute a characteristic of a sublanguage and remains relevant to corpus-level discrimination.

Third, the empirical validation is restricted to the sublanguage of EMA documents. This domain is a suitable test case because it is highly standardized and governed by strong communicative and regulatory conventions. Nevertheless, the relevance and behavior of individual measures may differ across other biomedical genres, such as clinical notes, scientific abstracts, and radiology reports, and across specialized domains beyond biomedicine. 

Fourth, the multivariate analysis did not calibrate as expected. Although the RF could not distinguish the authentic biomedical corpus from the independent human upper bound, the paired RF contrast of the upper bound was farther from zero than that of the non-grammatical unigram baseline. Comparable domain discriminability can thus arise from linguistically different feature configurations, so neither $\Delta_{\mathrm{RF}}$ nor $R_{\mathrm{RF}}$ provides evidence of linguistic fidelity on its own. We therefore report the multivariate results as exploratory diagnostics and use the upper-bound deviation only as a descriptive tolerance band. 

Fifth, our empirical results reflect one configuration of the framework. Beyond the data-related factors noted above, we combined three divergence measures (Cohen's $d$, WD, and JSD) with Borda aggregation and permutation testing, and relied on a single feature extractor, LFTK. 

\section*{Ethical Considerations}
We do not see any ethical risks connected to this work. All experiments were conducted with publicly available data and open-source software, and our code and materials are openly available.

\subsection*{CRediT Authorship Contribution Statement}
\textbf{Justin Hofenbitzer:} Conceptualization, Data Curation, Formal Analysis, Investigation, Methodology, Software, Visualization, Writing the Original Draft;
\textbf{Jacqueline Lammert:} Conceptualization, Validation, 
Review and Editing;
\mbox{\textbf{Bernhard Haller:}} Methodology, Validation, Review and Editing;
\textbf{Martin Boeker:} Funding acquisition, Validation, Review and Editing;
\textbf{Diego Frassinelli:} Conceptualization, Methodology, Validation, Review and Editing.

\subsection*{Use of LLM-based Tooling}
The authors acknowledge the use of LLM-based tools to support coding, grammatical and stylistic improvements of this manuscript.

\section*{Acknowledgments}
We would like to thank our colleagues at the Chair of Medical Informatics (TUM) and the MaiNLP lab (LMU) for the many helpful discussions. We owe special thanks to Elina Arlanch, Claudio Benzoni, Johanna Eicher, Andreas Enterrottacher, Jonatan Frank, Leen Houri, Marie Köchert, Carlotta Lukarsch, Lukas Mischinger, Peter Pallaoro, Viet Pham, Natyra Tahiri, and Eva Maria Vecchi for discussions, peer-reviewing, and technical support. We are thankful for the valuable discussions with the anonymous reviewers and area chairs during submission in the ACL Rolling Review. 

This work was funded by the German Ministry of Research, Technology, and Space under the grant 01ZZ2314A.

\bibliography{latex/bibjh}

\begin{thebibliography}{72}
\providecommand{\natexlab}[1]{#1}

\bibitem[{Aksenova et~al.(2025)Aksenova, Zverkov, Dainese, Nikitin, and
  Marttinen}]{aksenova2025minilingua}
Anna Aksenova, Boris Zverkov, Nicola Dainese, Alexander Nikitin, and Pekka
  Marttinen. 2025.
\newblock \href {https://doi.org/10.48550/ARXIV.2512.13298} {{MiniLingua: A
  Small Open-Source LLM for European Languages}}.
\newblock \emph{arXiv preprint}.

\bibitem[{Arrow(2012)}]{arrow2012social}
Kenneth~J. Arrow. 2012.
\newblock \href {https://www.jstor.org/stable/j.ctt1nqb90} {\emph{Social
  {Choice} and {Individual} {Values}: {Third} {Edition}}}.
\newblock Yale University Press.

\bibitem[{Barone et~al.(2026)Barone, Di~Serio, Moio, Postiglione, Riccio,
  Romano, and Moscato}]{barone2026can}
Mariano Barone, Francesco Di~Serio, Roberto Moio, Marco Postiglione, Giuseppe
  Riccio, Antonio Romano, and Vincenzo Moscato. 2026.
\newblock \href {https://doi.org/10.48550/ARXIV.2604.20791} {{Can "AI" Be a
  Doctor? A Study of Empathy, Readability, and Alignment in Clinical LLMs}}.
\newblock \emph{Preprint}, arXiv:2604.20791.

\bibitem[{Becker et~al.(2024)Becker, Wahle, Gipp, and Ruas}]{becker2024text}
Jonas Becker, Jan~Philip Wahle, Bela Gipp, and Terry Ruas. 2024.
\newblock \href {https://doi.org/10.48550/arXiv.2405.15604} {Text {Generation}:
  {A} {Systematic} {Literature} {Review} of {Tasks}, {Evaluation}, and
  {Challenges}}.
\newblock \emph{arXiv preprint}.
\newblock ArXiv:2405.15604 [cs].

\bibitem[{Ben~Abacha et~al.(2023)Ben~Abacha, Yim, Michalopoulos, and
  Lin}]{benabacha2023investigation}
Asma Ben~Abacha, Wen-wai Yim, George Michalopoulos, and Thomas Lin. 2023.
\newblock \href {https://doi.org/10.18653/v1/2023.findings-acl.161} {An
  {Investigation} of {Evaluation} {Methods} in {Automatic} {Medical} {Note}
  {Generation}}.
\newblock In \emph{Findings of the {Association} for {Computational}
  {Linguistics}: {ACL} 2023}, pages 2575--2588, Toronto, Canada. Association
  for Computational Linguistics.

\bibitem[{Benjamini and Hochberg(1995)}]{benjamini1995controlling}
Yoav Benjamini and Yosef Hochberg. 1995.
\newblock \href {https://www.jstor.org/stable/2346101} {Controlling the {False}
  {Discovery} {Rate}: {A} {Practical} and {Powerful} {Approach} to {Multiple}
  {Testing}}.
\newblock \emph{Journal of the Royal Statistical Society. Series B
  (Methodological)}, 57(1):289--300.

\bibitem[{Biber(1988)}]{biber1988variation}
Douglas Biber. 1988.
\newblock \href {https://doi.org/10.1017/cbo9780511621024} {\emph{Variation
  across Speech and Writing}}.
\newblock Cambridge University Press, Cambridge.

\bibitem[{Biber and Gray(2013)}]{biber2013identifying}
Douglas Biber and Bethany Gray. 2013.
\newblock \href {https://doi.org/10.1017/cbo9780511792519.026} {{Identifying
  Multi-Dimensional Patterns of Variation across Registers}}.
\newblock In Manfred Krug and Julia Schl{\"u}ter, editors, \emph{Research
  Methods in Language Variation and Change}, pages 402--420. Cambridge
  University Press.

\bibitem[{Bross et~al.(1972)Bross, Shapiro, and Anderson}]{bross1972how}
Irwin D.~J. Bross, P.~A. Shapiro, and B.~B. Anderson. 1972.
\newblock \href {https://doi.org/10.1126/science.176.4041.1303} {How
  {Information} {Is} {Carried} in {Scientific} {Sub}-{Languages}}.
\newblock \emph{Science}, 176(4041):1303--1307.

\bibitem[{Christophe et~al.(2024)Christophe, Kanithi, Raha, Khan, and
  Pimentel}]{christophe2024med42}
Clément Christophe, Praveen~K Kanithi, Tathagata Raha, Shadab Khan, and
  Marco~AF Pimentel. 2024.
\newblock \href {https://doi.org/10.48550/ARXIV.2408.06142} {{Med42-v2: A Suite
  of Clinical LLMs}}.
\newblock \emph{arXiv preprint}.

\bibitem[{Cohen(1988)}]{cohen1988}
Jacob Cohen. 1988.
\newblock \emph{Statistical power analysis for the behavioral sciences}.
\newblock Academic press.

\bibitem[{Doing-Harris et~al.(2013)Doing-Harris, Patterson, Igo, and
  Hurdle}]{doingharris2013document}
Kristina Doing-Harris, Olga Patterson, Sean Igo, and John Hurdle. 2013.
\newblock \href {https://doi.org/10.1145/2512089.2512101} {Document sublanguage
  clustering to detect medical specialty in cross-institutional clinical
  texts}.
\newblock In \emph{Proceedings of the 7th international workshop on {Data} and
  text mining in biomedical informatics}, {DTMBIO} '13, pages 9--12, New York,
  NY, USA. Association for Computing Machinery.

\bibitem[{Egbert and Biber(2023)}]{egbert2023key}
Jesse Egbert and Douglas Biber. 2023.
\newblock \href {https://doi.org/10.3366/cor.2023.0275} {{Key Feature Analysis:
  A Simple, Yet Powerful Method for Comparing Text Varieties}}.
\newblock \emph{Corpora}, 18(1):121--133.

\bibitem[{Ekgren et~al.(2024)Ekgren, Cuba~Gyllensten, Stollenwerk, {\"O}hman,
  Isbister, Gogoulou, Carlsson, Casademont, and
  Sahlgren}]{ekgren-etal-2024-gpt}
Ariel Ekgren, Amaru Cuba~Gyllensten, Felix Stollenwerk, Joey {\"O}hman, Tim
  Isbister, Evangelia Gogoulou, Fredrik Carlsson, Judit Casademont, and Magnus
  Sahlgren. 2024.
\newblock \href {https://aclanthology.org/2024.lrec-main.695/} {{GPT}-{SW}3: An
  autoregressive language model for the {S}candinavian languages}.
\newblock In \emph{Proceedings of the 2024 Joint International Conference on
  Computational Linguistics, Language Resources and Evaluation (LREC-COLING
  2024)}, pages 7886--7900, Torino, Italia. ELRA and ICCL.

\bibitem[{Faysse et~al.(2025)Faysse, Fernandes, Guerreiro, Loison, Alves,
  Corro, Boizard, Alves, Rei, Martins, Casademunt, Yvon, Martins, Viaud,
  HUDELOT, and Colombo}]{faysse2025croissantllm}
Manuel Faysse, Patrick Fernandes, Nuno~M Guerreiro, Ant{\'o}nio Loison,
  Duarte~Miguel Alves, Caio Corro, Nicolas Boizard, Jo{\~a}o Alves, Ricardo
  Rei, Pedro~Henrique Martins, Antoni~Bigata Casademunt, Fran{\c{c}}ois Yvon,
  Andre Martins, Gautier Viaud, CELINE HUDELOT, and Pierre Colombo. 2025.
\newblock \href {https://openreview.net/forum?id=uA19Xo1o31} {{CroissantLLM: A
  Truly Bilingual French-English Language Model}}.
\newblock \emph{Transactions on Machine Learning Research}.

\bibitem[{Fitterer et~al.(2025)Fitterer, Gangl, and
  Ulbrich}]{fitterer2025testing}
Sarah Fitterer, Dominik Gangl, and Jannes Ulbrich. 2025.
\newblock \href {https://doi.org/10.18653/v1/2025.acl-srw.95} {Testing
  {English} {News} {Articles} for {Lexical} {Homogenization} {Due} to
  {Widespread} {Use} of {Large} {Language} {Models}}.
\newblock In \emph{Proceedings of the 63rd {Annual} {Meeting} of the
  {Association} for {Computational} {Linguistics} ({Volume} 4: {Student}
  {Research} {Workshop})}, pages 1239--1245, Vienna, Austria. Association for
  Computational Linguistics.

\bibitem[{Friedman et~al.(2002)Friedman, Kra, and Rzhetsky}]{friedman2002twoa}
Carol Friedman, Pauline Kra, and Andrey Rzhetsky. 2002.
\newblock \href {https://doi.org/10.1016/S1532-0464(03)00012-1} {Two biomedical
  sublanguages: a description based on the theories of {Zellig} {Harris}}.
\newblock \emph{Journal of Biomedical Informatics}, 35(4):222--235.

\bibitem[{Ganin et~al.(2017)Ganin, Ustinova, Ajakan, Germain, Larochelle,
  Laviolette, Marchand, and Lempitsky}]{ganin2016domain}
Yaroslav Ganin, Evgeniya Ustinova, Hana Ajakan, Pascal Germain, Hugo
  Larochelle, François Laviolette, Mario Marchand, and Victor Lempitsky. 2017.
\newblock \href {https://doi.org/10.1007/978-3-319-58347-1_10}
  {Domain-adversarial training of neural networks}.
\newblock In Gabriela Csurka, editor, \emph{Domain Adaptation in Computer
  Vision Applications}, pages 189--209. Springer International Publishing.

\bibitem[{Gao et~al.(2025)Gao, Hu, Yin, Ruan, Pu, and Wan}]{gao2025llm}
Mingqi Gao, Xinyu Hu, Xunjian Yin, Jie Ruan, Xiao Pu, and Xiaojun Wan. 2025.
\newblock \href {https://doi.org/10.1162/coli_a_00561} {{LLM-based NLG
  Evaluation: Current Status and Challenges}}.
\newblock \emph{Computational Linguistics}, 51(2):661--687.

\bibitem[{{Gemma Team}(2025)}]{gemma_2025}
{Gemma Team}. 2025.
\newblock \href {https://doi.org/10.48550/ARXIV.2503.19786} {{Gemma 3 Technical
  Report}}.
\newblock \emph{Preprint}, arXiv:2503.19786.

\bibitem[{Goldhahn et~al.(2012)Goldhahn, Eckart, and
  Quasthoff}]{goldhahn2012building}
Dirk Goldhahn, Thomas Eckart, and Uwe Quasthoff. 2012.
\newblock \href {https://aclanthology.org/L12-1154/} {Building {Large}
  {Monolingual} {Dictionaries} at the {Leipzig} {Corpora} {Collection}: {From}
  100 to 200 {Languages}}.
\newblock In \emph{Proceedings of the {Eighth} {International} {Conference} on
  {Language} {Resources} and {Evaluation} ({LREC}'12)}, pages 759--765,
  Istanbul, Turkey. European Language Resources Association (ELRA).

\bibitem[{Gonzalez-Agirre et~al.(2025)Gonzalez-Agirre, Pàmies, Llop, Baucells,
  Da~Dalt, Tamayo, Saiz, Espuña, Prats, Aula-Blasco, Mina, Pikabea, Rubio,
  Shvets, Sallés, Lacunza, Palomar, Falcão, Tormo, Vasquez-Reina, Marimon,
  Pareras, Ruiz-Fernández, and Villegas}]{gonzalezagirre2025salamandra}
Aitor Gonzalez-Agirre, Marc Pàmies, Joan Llop, Irene Baucells, Severino
  Da~Dalt, Daniel Tamayo, José~Javier Saiz, Ferran Espuña, Jaume Prats,
  Javier Aula-Blasco, Mario Mina, Iñigo Pikabea, Adrián Rubio, Alexander
  Shvets, Anna Sallés, Iñaki Lacunza, Jorge Palomar, Júlia Falcão, Lucía
  Tormo, and 5 others. 2025.
\newblock \href {https://doi.org/10.48550/ARXIV.2502.08489} {{Salamandra
  Technical Report}}.
\newblock \emph{Preprint}, arXiv:2502.08489.

\bibitem[{Grattafiori et~al.(2024)Grattafiori, Dubey, Jauhri, Pandey, Kadian,
  Al-Dahle, Letman, Mathur, Schelten, Vaughan, Yang, Fan, Goyal, Hartshorn,
  Yang, Mitra, Sravankumar, Korenev, Hinsvark, Rao, Zhang, Rodriguez,
  Gregerson, Spataru, Roziere, Biron, Tang, Chern, Caucheteux, Nayak, Bi,
  Marra, McConnell, Keller, Touret, Wu, Wong, Ferrer, Nikolaidis, Allonsius,
  Song, Pintz, Livshits, Wyatt, Esiobu, Choudhary, Mahajan, Garcia-Olano,
  Perino, Hupkes, Lakomkin, AlBadawy, Lobanova, Dinan, Smith, Radenovic,
  Guzmán, Zhang, Synnaeve, Lee, Anderson, Thattai, Nail, Mialon, Pang,
  Cucurell, Nguyen, Korevaar, Xu, Touvron, Zarov, Ibarra, Kloumann, Misra,
  Evtimov, Zhang, Copet, Lee, Geffert, Vranes, Park, Mahadeokar, Shah, van~der
  Linde, Billock, Hong, Lee, Fu, Chi, Huang, Liu, Wang, Yu, Bitton, Spisak,
  Park, Rocca, Johnstun, Saxe, Jia, Alwala, Prasad, Upasani, Plawiak, Li,
  Heafield, Stone, El-Arini, Iyer, Malik, Chiu, Bhalla, Lakhotia,
  Rantala-Yeary, van~der Maaten, Chen, Tan, Jenkins, Martin, Madaan, Malo,
  Blecher, Landzaat, de~Oliveira, Muzzi, Pasupuleti, Singh, Paluri, Kardas,
  Tsimpoukelli, Oldham, Rita, Pavlova, Kambadur, Lewis, Si, Singh, Hassan,
  Goyal, Torabi, Bashlykov, Bogoychev, Chatterji, Zhang, Duchenne, Çelebi,
  Alrassy, Zhang, Li, Vasic, Weng, Bhargava, Dubal, Krishnan, Koura, Xu, He,
  Dong, Srinivasan, Ganapathy, Calderer, Cabral, Stojnic, Raileanu, Maheswari,
  Girdhar, Patel, Sauvestre, Polidoro, Sumbaly, Taylor, Silva, Hou, Wang,
  Hosseini, Chennabasappa, Singh, Bell, Kim, Edunov, Nie, Narang, Raparthy,
  Shen, Wan, Bhosale, Zhang, Vandenhende, Batra, Whitman, Sootla, Collot,
  Gururangan, Borodinsky, Herman, Fowler, Sheasha, Georgiou, Scialom,
  Speckbacher, Mihaylov, Xiao, Karn, Goswami, Gupta, Ramanathan, Kerkez,
  Gonguet, Do, Vogeti, Albiero, Petrovic, Chu, Xiong, Fu, Meers, Martinet,
  Wang, Wang, Tan, Xia, Xie, Jia, Wang, Goldschlag, Gaur, Babaei, Wen, Song,
  Zhang, Li, Mao, Coudert, Yan, Chen, Papakipos, Singh, Srivastava, Jain,
  Kelsey, Shajnfeld, Gangidi, Victoria, Goldstand, Menon, Sharma, Boesenberg,
  Baevski, Feinstein, Kallet, Sangani, Teo, Yunus, Lupu, Alvarado, Caples, Gu,
  Ho, Poulton, Ryan, Ramchandani, Dong, Franco, Goyal, Saraf, Chowdhury,
  Gabriel, Bharambe, Eisenman, Yazdan, James, Maurer, Leonhardi, Huang, Loyd,
  De~Paola, Paranjape, Liu, Wu, Ni, Hancock, Wasti, Spence, Stojkovic, Gamido,
  Montalvo, Parker, Burton, Mejia, Liu, Wang, Kim, Zhou, Hu, Chu, Cai, Tindal,
  Feichtenhofer, Gao, Civin, Beaty, Kreymer, Li, Adkins, Xu, Testuggine, David,
  Parikh, Liskovich, Foss, Wang, Le, Holland, Dowling, Jamil, Montgomery,
  Presani, Hahn, Wood, Le, Brinkman, Arcaute, Dunbar, Smothers, Sun, Kreuk,
  Tian, Kokkinos, Ozgenel, Caggioni, Kanayet, Seide, Florez, Schwarz, Badeer,
  Swee, Halpern, Herman, Sizov, Zhang, Lakshminarayanan, Inan, Shojanazeri,
  Zou, Wang, Zha, Habeeb, Rudolph, Suk, Aspegren, Goldman, Zhan, Damlaj,
  Molybog, Tufanov, Leontiadis, Veliche, Gat, Weissman, Geboski, Kohli, Lam,
  Asher, Gaya, Marcus, Tang, Chan, Zhen, Reizenstein, Teboul, Zhong, Jin, Yang,
  Cummings, Carvill, Shepard, McPhie, Torres, Ginsburg, Wang, Wu, U, Saxena,
  Khandelwal, Zand, Matosich, Veeraraghavan, Michelena, Li, Jagadeesh, Huang,
  Chawla, Huang, Chen, Garg, A, Silva, Bell, Zhang, Guo, Yu, Moshkovich,
  Wehrstedt, Khabsa, Avalani, Bhatt, Mankus, Hasson, Lennie, Reso, Groshev,
  Naumov, Lathi, Keneally, Liu, Seltzer, Valko, Restrepo, Patel, Vyatskov,
  Samvelyan, Clark, Macey, Wang, Hermoso, Metanat, Rastegari, Bansal,
  Santhanam, Parks, White, Bawa, Singhal, Egebo, Usunier, Mehta, Laptev, Dong,
  Cheng, Chernoguz, Hart, Salpekar, Kalinli, Kent, Parekh, Saab, Balaji,
  Rittner, Bontrager, Roux, Dollar, Zvyagina, Ratanchandani, Yuvraj, Liang,
  Alao, Rodriguez, Ayub, Murthy, Nayani, Mitra, Parthasarathy, Li, Hogan,
  Battey, Wang, Howes, Rinott, Mehta, Siby, Bondu, Datta, Chugh, Hunt, Dhillon,
  Sidorov, Pan, Mahajan, Verma, Yamamoto, Ramaswamy, Lindsay, Lindsay, Feng,
  Lin, Zha, Patil, Shankar, Zhang, Zhang, Wang, Agarwal, Sajuyigbe, Chintala,
  Max, Chen, Kehoe, Satterfield, Govindaprasad, Gupta, Deng, Cho, Virk,
  Subramanian, Choudhury, Goldman, Remez, Glaser, Best, Koehler, Robinson, Li,
  Zhang, Matthews, Chou, Shaked, Vontimitta, Ajayi, Montanez, Mohan, Kumar,
  Mangla, Ionescu, Poenaru, Mihailescu, Ivanov, Li, Wang, Jiang, Bouaziz,
  Constable, Tang, Wu, Wang, Wu, Gao, Kleinman, Chen, Hu, Jia, Qi, Li, Zhang,
  Zhang, Adi, Nam, Wang, Zhao, Hao, Qian, Li, He, Rait, DeVito, Rosnbrick, Wen,
  Yang, Zhao, and Ma}]{grattafiori2024llama}
Aaron Grattafiori, Abhimanyu Dubey, Abhinav Jauhri, Abhinav Pandey, Abhishek
  Kadian, Ahmad Al-Dahle, Aiesha Letman, Akhil Mathur, Alan Schelten, Alex
  Vaughan, Amy Yang, Angela Fan, Anirudh Goyal, Anthony Hartshorn, Aobo Yang,
  Archi Mitra, Archie Sravankumar, Artem Korenev, Arthur Hinsvark, and 540
  others. 2024.
\newblock \href {https://doi.org/10.48550/ARXIV.2407.21783} {{The Llama 3 Herd
  of Models}}.
\newblock \emph{Preprint}, arXiv:2407.21783.

\bibitem[{Gretton et~al.(2012)Gretton, Borgwardt, Rasch, Schölkopf, and
  Smola}]{gretton2012kernel}
Arthur Gretton, Karsten~M. Borgwardt, Malte~J. Rasch, Bernhard Schölkopf, and
  Alexander Smola. 2012.
\newblock \href {https://www.jmlr.org/papers/v13/gretton12a.html} {{A Kernel
  Two-Sample Test}}.
\newblock \emph{Journal of Machine Learning Research}, 13:723--773.

\bibitem[{Grishman et~al.(1986)Grishman, Hirschman, and
  Nhan}]{grishman1986discovery}
Ralph Grishman, Lynette Hirschman, and Ngo~Thanh Nhan. 1986.
\newblock \href {https://aclanthology.org/J86-3002} {Discovery {Procedures} for
  {Sublanguage} {Selectional} {Patterns}: {Initial} {Experiments}}.
\newblock \emph{Computational Linguistics}, 12(3):205--215.

\bibitem[{Harris(1968)}]{harris1968mathematical}
Zellig~S. Harris. 1968.
\newblock \emph{{Mathematical Structures of Language}}.
\newblock Wiley, New York.

\bibitem[{Hernández-Cano et~al.(2026)Hernández-Cano, Hägele, Huang, Romanou,
  Solergibert, Pásztor, Messmer, Garbaya, Ďurech, Hakimi, Giraldo,
  Ismayilzada, Foroutan, Moalla, Chen, Sabolčec, Xu, Aerni, AlKhamissi,
  Marinas, Amani, Ansaripour, Badanin, Benoit, Boros, Browning, Bösch,
  Böther, Canova, Challier, Charmillot, Coles, Deriu, Devos, Drescher,
  Dzenhaliou, Ehrmann, Fan, Fan, Gao, Gila, Grandury, Hashemi, Hoyle, Jiang,
  Klein, Kucharavy, Kucherenko, Lübeck, Machacek, Manitaras, Marfurt, Matoba,
  Matrenok, Mendonça, Mohamed, Montariol, Mouchel, Najem-Meyer, Ni, Oliva,
  Pagliardini, Palme, Panferov, Paoletti, Passerini, Pavlov, Poiroux, Ponkshe,
  Ranchin, Rando, Sauser, Saydaliev, Sayfiddinov, Schneider, Schuppli,
  Scialanga, Semenov, Shridhar, Singhal, Sotnikova, Sternfeld, Tarun,
  Teiletche, Vamvas, Yao, Zhao, Ilic, Klimovic, Krause, Gulcehre, Rosenthal,
  Ash, Tramèr, VandeVondele, Veraldi, Rajman, Schulthess, Hoefler, Bosselut,
  Jaggi, and Schlag}]{hernandezcano2026apertus}
Alejandro Hernández-Cano, Alexander Hägele, Allen~Hao Huang, Angelika
  Romanou, Antoni-Joan Solergibert, Barna Pásztor, Bettina Messmer, Dhia
  Garbaya, Eduard~Frank Ďurech, Ido Hakimi, Juan~Garcia Giraldo, Mete
  Ismayilzada, Negar Foroutan, Skander Moalla, Tiancheng Chen, Vinko Sabolčec,
  Yixuan Xu, Michael Aerni, Badr AlKhamissi, and 83 others. 2026.
\newblock \href {https://doi.org/10.18653/v1/2026.acl-long.2172} {{Apertus:
  Democratizing Open and Compliant LLMs for Global Language Environments}}.
\newblock In \emph{Proceedings of the 64th Annual Meeting of the Association
  for Computational Linguistics (Volume 1: Long Papers)}, pages 46877--46955.
  Association for Computational Linguistics.

\bibitem[{Honovich et~al.(2022)Honovich, Aharoni, Herzig, Taitelbaum,
  Kukliansy, Cohen, Scialom, Szpektor, Hassidim, and
  Matias}]{honovich-etal-2022-true-evaluating}
Or~Honovich, Roee Aharoni, Jonathan Herzig, Hagai Taitelbaum, Doron Kukliansy,
  Vered Cohen, Thomas Scialom, Idan Szpektor, Avinatan Hassidim, and Yossi
  Matias. 2022.
\newblock \href {https://doi.org/10.18653/v1/2022.naacl-main.287} {{TRUE}:
  Re-evaluating factual consistency evaluation}.
\newblock In \emph{Proceedings of the 2022 Conference of the North American
  Chapter of the Association for Computational Linguistics: Human Language
  Technologies}, pages 3905--3920, Seattle, United States. Association for
  Computational Linguistics.

\bibitem[{Jumelet et~al.(2026)Jumelet, Weissweiler, Nivre, and
  Bisazza}]{jumelet2026multiblimp}
Jaap Jumelet, Leonie Weissweiler, Joakim Nivre, and Arianna Bisazza. 2026.
\newblock \href {https://doi.org/10.1162/TACL.a.600} {{MultiBLiMP} 1.0: {A}
  {Massively} {Multilingual} {Benchmark} of {Linguistic} {Minimal} {Pairs}}.
\newblock \emph{Transactions of the Association for Computational Linguistics},
  14:193--216.

\bibitem[{Kantorovich(1960)}]{kantorovich1960mathematical}
Leonid~V. Kantorovich. 1960.
\newblock \href {https://doi.org/10.1287/mnsc.6.4.366} {Mathematical {Methods}
  of {Organizing} and {Planning} {Production}}.
\newblock \emph{Management Science}, 6(4):366--422.

\bibitem[{Kittredge(1982)}]{kittredge1982sublanguages}
Richard Kittredge. 1982.
\newblock \href {https://aclanthology.org/J82-2006/} {Sublanguages}.
\newblock \emph{American Journal of Computational Linguistics}, 8(2):79--84.

\bibitem[{Kocoń et~al.(2025)Kocoń, Piasecki, Janz, Ferdinan, Radliński,
  Koptyra, Oleksy, Woźniak, Walkowiak, Wojtasik, Moska, Naskręt, Walkowiak,
  Gniewkowski, Szyc, Motyka, Banach, Dalasiński, Rudnicka, Alberski,
  Walkowiak, Szczęsny, Markiewicz, Bernaś, Mazur, Żyta, Tykierko, Chodak,
  Kajdanowicz, Kazienko, Karlińska, Seweryn, Kołos, Chrabąszcz, Lorenc,
  Krasnodębska, Wilczek, Dziewulska, Betscher, Cieślińska, Kowol, Mikoś,
  Trzciński, Krutul, Kozłowski, Dadas, Poświata, Perełkiewicz, Grębowiec,
  Kazuła, Białas, Roszko, Roszko, Vaičenonienė, Utka, Levchuk, Kowalski,
  Prawdzic-Jankowska, Ogrodniczuk, Borys, Bulińska, Gumienna, Kieraś,
  Komosińska, Krasnowska-Kieraś, Kobyliński, Lewandowska, Łaziński,
  Łątkowski, Mastalerz, Milewicz, Mykowiecka, Peljak-Łapińska, Penno,
  Przybysz, Rudolf, Rybak, Saputa, Tomaszewska, Wawer, Woliński, Wołoszyn,
  Wróblewska, Żuk, Żarnecki, Kaczyński, Cichosz, Deckert, Garnys,
  Grabarczyk, Janowski, Karasińska, Kujawiak, Misztela, Szymańska, Walkusz,
  Siek, Kwiatkowski, and Pęzik}]{kocon2025pllum}
Jan Kocoń, Maciej Piasecki, Arkadiusz Janz, Teddy Ferdinan, Łukasz
  Radliński, Bartłomiej Koptyra, Marcin Oleksy, Stanisław Woźniak, Paweł
  Walkowiak, Konrad Wojtasik, Julia Moska, Tomasz Naskręt, Bartosz Walkowiak,
  Mateusz Gniewkowski, Kamil Szyc, Dawid Motyka, Dawid Banach, Jonatan
  Dalasiński, Ewa Rudnicka, and 80 others. 2025.
\newblock \href {https://doi.org/10.48550/ARXIV.2511.03823} {{PLLuM: A Family
  of Polish Large Language Models}}.
\newblock \emph{arXiv preprint}.

\bibitem[{Kullback and Leibler(1951)}]{kullback1951information}
Solomon Kullback and Richard~A. Leibler. 1951.
\newblock \href {https://doi.org/10.1214/aoms/1177729694} {On {Information} and
  {Sufficiency}}.
\newblock \emph{The Annals of Mathematical Statistics}, 22(1):79--86.

\bibitem[{Kwon et~al.(2023)Kwon, Li, Zhuang, Sheng, Zheng, Yu, Gonzalez, Zhang,
  and Stoica}]{kwon2023efficient}
Woosuk Kwon, Zhuohan Li, Siyuan Zhuang, Ying Sheng, Lianmin Zheng, Cody~Hao Yu,
  Joseph Gonzalez, Hao Zhang, and Ion Stoica. 2023.
\newblock \href {https://doi.org/10.1145/3600006.3613165} {{Efficient Memory
  Management for Large Language Model Serving with PagedAttention}}.
\newblock In \emph{Proceedings of the 29th Symposium on Operating Systems
  Principles}, SOSP ’23, pages 611--626. ACM.

\bibitem[{Labrak et~al.(2024)Labrak, Bazoge, Morin, Gourraud, Rouvier, and
  Dufour}]{labrak2024biomistral}
Yanis Labrak, Adrien Bazoge, Emmanuel Morin, Pierre-Antoine Gourraud, Mickael
  Rouvier, and Richard Dufour. 2024.
\newblock \href {https://doi.org/10.18653/v1/2024.findings-acl.348}
  {{BioMistral: A Collection of Open-Source Pretrained Large Language Models
  for Medical Domains}}.
\newblock In \emph{Findings of the Association for Computational Linguistics
  ACL 2024}, pages 5848--5864. Association for Computational Linguistics.

\bibitem[{Lee and Lee(2023)}]{lee2023lftk}
Bruce~W. Lee and Jason Lee. 2023.
\newblock \href {https://doi.org/10.18653/v1/2023.bea-1.1} {{LFTK}:
  {Handcrafted} {Features} in {Computational} {Linguistics}}.
\newblock In \emph{Proceedings of the 18th {Workshop} on {Innovative} {Use} of
  {NLP} for {Building} {Educational} {Applications} ({BEA} 2023)}, pages 1--19,
  Toronto, Canada. Association for Computational Linguistics.

\bibitem[{Lin(2004)}]{lin2004rouge}
Chin-Yew Lin. 2004.
\newblock \href {https://aclanthology.org/W04-1013/} {{ROUGE}: {A} {Package}
  for {Automatic} {Evaluation} of {Summaries}}.
\newblock In \emph{Text {Summarization} {Branches} {Out}}, pages 74--81,
  Barcelona, Spain. Association for Computational Linguistics.

\bibitem[{Lin(1991)}]{lin1991divergence}
Jianhua Lin. 1991.
\newblock \href {https://doi.org/10.1109/18.61115} {Divergence measures based
  on the {Shannon} entropy}.
\newblock \emph{IEEE Transactions on Information Theory}, 37(1):145--151.

\bibitem[{Lippincott et~al.(2011)Lippincott, Séaghdha, and
  Korhonen}]{lippincott2011exploring}
Thomas Lippincott, Diarmuid~Ó. Séaghdha, and Anna Korhonen. 2011.
\newblock \href {https://doi.org/10.1186/1471-2105-12-212} {Exploring subdomain
  variation in biomedical language}.
\newblock \emph{BMC Bioinformatics}, 12(1):212.

\bibitem[{Lippincott et~al.(2010)Lippincott, {\'O}.~S{\'e}aghdha, Sun, and
  Korhonen}]{lippincott2010exploring}
Tom Lippincott, Diarmuid {\'O}.~S{\'e}aghdha, Lin Sun, and Anna Korhonen. 2010.
\newblock \href {https://aclanthology.org/C10-1078/} {Exploring variation
  across biomedical subdomains}.
\newblock In \emph{Proceedings of the 23rd International Conference on
  Computational Linguistics (Coling 2010)}, pages 689--697, Beijing, China.
  Coling 2010 Organizing Committee.

\bibitem[{Liu et~al.(2026)Liu, Khandelwal, Subramanian, Jouault, Rastogi,
  Sadé, Jeffares, Jiang, Cahill, Gavaudan, Sablayrolles, Héliou, You,
  Ehrenberg, Lo, Eliseev, Calvi, Sooriyarachchi, Bout, Rozière, De~Monicault,
  Lanfranchi, Barreau, Courtot, Grattarola, Dabert, Casas, Chane-Sane, Ahmed,
  Berrada, Ecrepont, Guinet, Novikov, Kunsch, Lample, Martin, Gupta,
  Ludziejewski, Rute, Studnia, Amar, Delas, Roberts, Yadav, Chandu, Jain,
  Aitchison, Fainsin, Blier, Zhao, Martin, Saulnier, Gao, Buyl, Jennings,
  Pellat, Prins, Poirée, Guillaumin, Dinot, Futeral, Darrin, Augustin,
  Chiquier, Schimpf, Grinsztajn, Gupta, Raghuraman, Bousquet, Duchenne, Wang,
  von Platen, Jacob, Wambergue, Kurylowicz, Muddireddy, Chagniot, Stock,
  Agrawal, Torroba, Sauvestre, Soletskyi, Menneer, Vaze, Barry, Gandhi,
  Waghjale, Gandhi, Ghosh, Mishra, Aithal, Antoniak, Scao, Cachet, Sorg,
  Lavril, Saada, Chabal, Foubert, Robert, Wang, Lawson, Bewley, Bewley,
  Edwards, Jamil, Tomasini, Nemychnikova, Phung, Maladière, Richard, Bouaziz,
  Li, Marshall, Li, Yang, Ouahidi, Wang, Tang, and Ramzi}]{liu2026ministral}
Alexander~H. Liu, Kartik Khandelwal, Sandeep Subramanian, Victor Jouault,
  Abhinav Rastogi, Adrien Sadé, Alan Jeffares, Albert Jiang, Alexandre Cahill,
  Alexandre Gavaudan, Alexandre Sablayrolles, Amélie Héliou, Amos You, Andy
  Ehrenberg, Andy Lo, Anton Eliseev, Antonia Calvi, Avinash Sooriyarachchi,
  Baptiste Bout, and 101 others. 2026.
\newblock \href {https://doi.org/10.48550/ARXIV.2601.08584} {Ministral 3}.
\newblock \emph{Preprint}, arXiv:2601.08584.

\bibitem[{Lopez-Paz and Oquab(2017)}]{lopezpaz2017revisiting}
David Lopez-Paz and Maxime Oquab. 2017.
\newblock \href {https://inria.hal.science/hal-01862834} {{Revisiting
  classifier two-sample tests}}.
\newblock In \emph{{International Conference on Learning Representations}},
  Toulon, France.

\bibitem[{Luo et~al.(2022)Luo, Sun, Xia, Qin, Zhang, Poon, and
  Liu}]{luo2022biogpta}
Renqian Luo, Liai Sun, Yingce Xia, Tao Qin, Sheng Zhang, Hoifung Poon, and
  Tie-Yan Liu. 2022.
\newblock \href {https://doi.org/10.1093/bib/bbac409} {{BioGPT: generative
  pre-trained transformer for biomedical text generation and mining}}.
\newblock \emph{Briefings in Bioinformatics}, 23(6).
\newblock Bbac409.

\bibitem[{Masala et~al.(2024)Masala, Ilie-Ablachim, Dima, Corlatescu, Zavelca,
  Olaru, Terian, Terian, Leordeanu, Velicu, Popescu, Dascalu, and
  Rebedea}]{masala2024vorbesti}
Mihai Masala, Denis Ilie-Ablachim, Alexandru Dima, Dragos~Georgian Corlatescu,
  Miruna-Andreea Zavelca, Ovio Olaru, Simina-Maria Terian, Andrei Terian,
  Marius Leordeanu, Horia Velicu, Marius Popescu, Mihai Dascalu, and Traian
  Rebedea. 2024.
\newblock \href {https://doi.org/10.18653/v1/2024.findings-emnlp.681}
  {“vorbești românește?” a recipe to train powerful romanian llms with
  english instructions}.
\newblock In \emph{Findings of the Association for Computational Linguistics:
  EMNLP 2024}, pages 11632--11647. Association for Computational Linguistics.

\bibitem[{McGovern et~al.(2025)McGovern, Stureborg, Suhara, and
  Alikaniotis}]{mcgovern2025your}
Hope McGovern, Rickard Stureborg, Yoshi Suhara, and Dimitris Alikaniotis. 2025.
\newblock \href {https://aclanthology.org/2025.genaidetect-1.6/} {Your {Large}
  {Language} {Models} are {Leaving} {Fingerprints}}.
\newblock In \emph{Proceedings of the {1stWorkshop} on {GenAI} {Content}
  {Detection} ({GenAIDetect})}, pages 85--95, Abu Dhabi, UAE. International
  Conference on Computational Linguistics.

\bibitem[{Moore and Lewis(2010)}]{moore2010intelligent}
Robert~C. Moore and William Lewis. 2010.
\newblock \href {https://aclanthology.org/P10-2041/} {{Intelligent Selection of
  Language Model Training Data}}.
\newblock In \emph{{Proceedings of the ACL 2010 Conference Short Papers}},
  pages 220--224. Association for Computational Linguistics.

\bibitem[{Nieth et~al.(2026)Nieth, Gracheva, Mahlberg, Eskofier, and
  Salin}]{nieth2026how}
Björn Nieth, Marianna Gracheva, Michaela Mahlberg, Bjoern Eskofier, and
  Emmanuelle Salin. 2026.
\newblock \href {https://doi.org/10.48550/ARXIV.2605.23651} {{How Human-Like
  Are Large Language Models? A Register-Aware Linguistic Evaluation
  Framework}}.
\newblock \emph{arXiv preprint}.

\bibitem[{{OpenAI} et~al.(2025){OpenAI}, Agarwal, Ahmad, Ai, Altman, Applebaum,
  Arbus, Arora, Bai, Baker, Bao, Barak, Bennett, Bertao, Brett, Brevdo,
  Brockman, Bubeck, Chang, Chen, Chen, Cheung, Clark, Cook, Dukhan, Dvorak,
  Fives, Fomenko, Garipov, Georgiev, Glaese, Gogineni, Goucher, Gross, Guzman,
  Hallman, Hehir, Heidecke, Helyar, Hu, Huet, Huh, Jain, Johnson, Koch, Kofman,
  Kundel, Kwon, Kyrylov, Le, Leclerc, Lennon, Lessans, Lezcano-Casado, Li, Li,
  Lin, Liss, Liu, Liu, Lu, Lu, Martinovic, McCallum, McGrath, McKinney,
  McLaughlin, Mei, Mostovoy, Mu, Myles, Neitz, Nichol, Pachocki, Paino, Palmie,
  Pantuliano, Parascandolo, Park, Pathak, Paz, Peran, Pimenov, Pokrass, Proehl,
  Qiu, Raila, Raso, Ren, Richardson, Robinson, Rotsted, Salman, Sanjeev,
  Schwarzer, Sculley, Sikchi, Simon, Singhal, Song, Stuckey, Sun, Tillet,
  Toizer, Tsimpourlas, Vyas, Wallace, Wang, Wang, Watkins, Weil, Wendling,
  Whinnery, Whitney, Wong, Yang, Yang, Yasunaga, Ying, Zaremba, Zhan, Zhang,
  Zhang, Zhang, and Zhao}]{openai2025gpt}
{OpenAI}, Sandhini Agarwal, Lama Ahmad, Jason Ai, Sam Altman, Andy Applebaum,
  Edwin Arbus, Rahul~K. Arora, Yu~Bai, Bowen Baker, Haiming Bao, Boaz Barak,
  Ally Bennett, Tyler Bertao, Nivedita Brett, Eugene Brevdo, Greg Brockman,
  Sebastien Bubeck, Che Chang, and 106 others. 2025.
\newblock \href {https://doi.org/10.48550/arXiv.2508.10925} {{gpt-oss-120b \&
  gpt-oss-20b Model Card}}.
\newblock \emph{Preprint}, arXiv:2508.10925.

\bibitem[{Orlando et~al.(2024)Orlando, Moroni, Huguet~Cabot, Conia, Barba,
  Orlandini, Fiameni, and Navigli}]{orlando-etal-2024-minerva}
Riccardo Orlando, Luca Moroni, Pere-Llu{\'i}s Huguet~Cabot, Simone Conia,
  Edoardo Barba, Sergio Orlandini, Giuseppe Fiameni, and Roberto Navigli. 2024.
\newblock \href {https://aclanthology.org/2024.clicit-1.77/} {Minerva {LLM}s:
  The first family of large language models trained from scratch on {I}talian
  data}.
\newblock In \emph{Proceedings of the Tenth Italian Conference on Computational
  Linguistics (CLiC-it 2024)}, pages 707--719, Pisa, Italy. CEUR Workshop
  Proceedings.

\bibitem[{Papineni et~al.(2001)Papineni, Roukos, Ward, and
  Zhu}]{papineni2001bleu}
Kishore Papineni, Salim Roukos, Todd Ward, and Wei-Jing Zhu. 2001.
\newblock \href {https://doi.org/10.3115/1073083.1073135} {{BLEU: a method for
  automatic evaluation of machine translation}}.
\newblock In \emph{Proceedings of the 40th Annual Meeting on Association for
  Computational Linguistics - ACL ’02}, ACL ’02, page 311. Association for
  Computational Linguistics.

\bibitem[{Pfister et~al.(2025)Pfister, Wunderle, and
  Hotho}]{pfister-etal-2025-llammlein}
Jan Pfister, Julia Wunderle, and Andreas Hotho. 2025.
\newblock \href {https://doi.org/10.18653/v1/2025.acl-long.111}
  {{LL}{\"a}{M}mlein: Transparent, compact and competitive {G}erman-only
  language models from scratch}.
\newblock In \emph{Proceedings of the 63rd Annual Meeting of the Association
  for Computational Linguistics (Volume 1: Long Papers)}, pages 2227--2246,
  Vienna, Austria. Association for Computational Linguistics.

\bibitem[{Pillutla et~al.(2023)Pillutla, Liu, Thickstun, Welleck, Swayamdipta,
  Zellers, Oh, Choi, and Harchaoui}]{pillutla2023mauve}
Krishna Pillutla, Lang Liu, John Thickstun, Sean Welleck, Swabha Swayamdipta,
  Rowan Zellers, Sewoong Oh, Yejin Choi, and Zaid Harchaoui. 2023.
\newblock \href {http://jmlr.org/papers/v24/23-0023.html} {{MAUVE Scores for
  Generative Models: Theory and Practice}}.
\newblock \emph{Journal of Machine Learning Research}, 24(356):1--92.

\bibitem[{Pillutla et~al.(2021)Pillutla, Swayamdipta, Zellers, Thickstun,
  Welleck, Choi, and Harchaoui}]{pillutla2021mauve}
Krishna Pillutla, Swabha Swayamdipta, Rowan Zellers, John Thickstun, Sean
  Welleck, Yejin Choi, and Zaid Harchaoui. 2021.
\newblock \href {https://dl.acm.org/doi/10.5555/3540261.3540629} {{MAUVE:
  Measuring the Gap Between Neural Text and Human Text using Divergence
  Frontiers}}.
\newblock In \emph{Proceedings of the 35th International Conference on Neural
  Information Processing Systems}, NIPS '21, Red Hook, NY, USA. Curran
  Associates Inc.

\bibitem[{Sellam et~al.(2020)Sellam, Das, and Parikh}]{sellam2020bleurt}
Thibault Sellam, Dipanjan Das, and Ankur Parikh. 2020.
\newblock \href {https://doi.org/10.18653/v1/2020.acl-main.704} {{BLEURT}:
  {Learning} {Robust} {Metrics} for {Text} {Generation}}.
\newblock In \emph{Proceedings of the 58th {Annual} {Meeting} of the
  {Association} for {Computational} {Linguistics}}, pages 7881--7892, Online.
  Association for Computational Linguistics.

\bibitem[{Sellergren et~al.(2025)Sellergren, Kazemzadeh, Jaroensri, Kiraly,
  Traverse, Kohlberger, Xu, Jamil, Hughes, Lau, Chen, Mahvar, Yatziv, Chen,
  Sterling, Baby, Baby, Lai, Schmidgall, Yang, Chen, Bjornsson, Reddy, Brush,
  Philbrick, Asiedu, Mezerreg, Hu, Yang, Tiwari, Jansen, Singh, Liu, Azizi,
  Kamath, Ferret, Pathak, Vieillard, Merhej, Perrin, Matejovicova, Ramé,
  Riviere, Rouillard, Mesnard, Cideron, Grill, Ramos, Yvinec, Casbon,
  Buchatskaya, Alayrac, Lepikhin, Feinberg, Borgeaud, Andreev, Hardin, Dadashi,
  Hussenot, Joulin, Bachem, Matias, Chou, Hassidim, Goel, Farabet, Barral,
  Warkentin, Shlens, Fleet, Cotruta, Sanseviero, Martins, Kirk, Rao, Shetty,
  Steiner, Kirmizibayrak, Pilgrim, Golden, and Yang}]{sellergren2025medgemma}
Andrew Sellergren, Sahar Kazemzadeh, Tiam Jaroensri, Atilla Kiraly, Madeleine
  Traverse, Timo Kohlberger, Shawn Xu, Fayaz Jamil, Cían Hughes, Charles Lau,
  Justin Chen, Fereshteh Mahvar, Liron Yatziv, Tiffany Chen, Bram Sterling,
  Stefanie~Anna Baby, Susanna~Maria Baby, Jeremy Lai, Samuel Schmidgall, and 62
  others. 2025.
\newblock \href {https://doi.org/10.48550/ARXIV.2507.05201} {{MedGemma
  Technical Report}}.
\newblock \emph{Preprint}, arXiv:2507.05201.

\bibitem[{Sharoff et~al.(2026)Sharoff, Baker, Hunt, and
  Simpson}]{sharoff2026almost}
Serge Sharoff, John Baker, Dr~David~Francis Hunt, and Alan Simpson. 2026.
\newblock \href {https://doi.org/10.18653/v1/2026.healing-1.10} {Almost
  clinical: Linguistic properties of synthetic electronic health records}.
\newblock In \emph{Proceedings of the 1st Workshop on Linguistic Analysis for
  Health (HeaLing 2026)}, pages 115--126. Association for Computational
  Linguistics.

\bibitem[{Sun et~al.(2025)Sun, Yin, Xu, Kolter, and
  Liu}]{sun2025idiosyncrasies}
Mingjie Sun, Yida Yin, Zhiqiu Xu, J.~Zico Kolter, and Zhuang Liu. 2025.
\newblock \href {https://dl.acm.org/doi/10.5555/3780338.3782638}
  {Idiosyncrasies in large language models}.
\newblock In \emph{Proceedings of the 42nd International Conference on Machine
  Learning}, ICML'25. JMLR.org.

\bibitem[{Temnikova et~al.(2014)Temnikova, Baumgartner~Jr., Hailu, Nikolova,
  McEnery, Kilgarriff, Angelova, and Cohen}]{temnikova2014sublanguage}
Irina Temnikova, William~A. Baumgartner~Jr., Negacy~D. Hailu, Ivelina Nikolova,
  Tony McEnery, Adam Kilgarriff, Galia Angelova, and K.~Bretonnel Cohen. 2014.
\newblock \href {https://aclanthology.org/L14-1531/} {{Sublanguage Corpus
  Analysis Toolkit: A tool for assessing the representativeness and sublanguage
  characteristics of corpora}}.
\newblock In \emph{Proceedings of the Ninth International Conference on
  Language Resources and Evaluation ({LREC}'14)}, pages 1714--1718, Reykjavik,
  Iceland. European Language Resources Association (ELRA).

\bibitem[{Tiedemann(2012)}]{tiedemann2012parallela}
Jörg Tiedemann. 2012.
\newblock {Parallel Data, Tools and Interfaces in OPUS}.
\newblock In \emph{Proceedings of the Eight International Conference on
  Language Resources and Evaluation (LREC'12)}, Istanbul, Turkey. European
  Language Resources Association (ELRA).

\bibitem[{Tong et~al.(2026)Tong, Wang, Li, Kawaguchi, and
  Hu}]{tong2026seedprints}
Yao Tong, Haonan Wang, Siquan Li, Kenji Kawaguchi, and Tianyang Hu. 2026.
\newblock \href {https://openreview.net/forum?id=Kan6Z0zzZi} {{SeedPrints:
  Fingerprints Can Even Tell Which Seed Your Large Language Model Was Trained
  From}}.
\newblock In \emph{The Fourteenth International Conference on Learning
  Representations}.

\bibitem[{Vanroy(2025)}]{vanroy2024fietje}
Bram Vanroy. 2025.
\newblock \href {https://www.clinjournal.org/clinj/article/view/213} {{Fietje:
  An open, efficient LLM for Dutch}}.
\newblock \emph{Computational Linguistics in the Netherlands Journal},
  14:473--504.

\bibitem[{Wang and Spitz(2025)}]{wang2025quantifying}
Mengying Wang and Andreas Spitz. 2025.
\newblock \href {https://doi.org/10.18653/v1/2025.findings-emnlp.1228}
  {Quantifying the {Risks} of {LLM}- and {Tool}-assisted {Rephrasing} to
  {Linguistic} {Diversity}}.
\newblock In \emph{Findings of the {Association} for {Computational}
  {Linguistics}: {EMNLP} 2025}, pages 22561--22574, Suzhou, China. Association
  for Computational Linguistics.

\bibitem[{Warstadt et~al.(2020)Warstadt, Parrish, Liu, Mohananey, Peng, Wang,
  and Bowman}]{warstadt2020blimp}
Alex Warstadt, Alicia Parrish, Haokun Liu, Anhad Mohananey, Wei Peng, Sheng-Fu
  Wang, and Samuel~R. Bowman. 2020.
\newblock \href {https://doi.org/10.1162/tacl_a_00321} {{BLiMP}: {The}
  {Benchmark} of {Linguistic} {Minimal} {Pairs} for {English}}.
\newblock \emph{Transactions of the Association for Computational Linguistics},
  8:377--392.

\bibitem[{Wolf et~al.(2020)Wolf, Debut, Sanh, Chaumond, Delangue, Moi, Cistac,
  Rault, Louf, Funtowicz, Davison, Shleifer, von Platen, Ma, Jernite, Plu, Xu,
  Le~Scao, Gugger, Drame, Lhoest, and Rush}]{wolf2020transformers}
Thomas Wolf, Lysandre Debut, Victor Sanh, Julien Chaumond, Clement Delangue,
  Anthony Moi, Pierric Cistac, Tim Rault, Remi Louf, Morgan Funtowicz, Joe
  Davison, Sam Shleifer, Patrick von Platen, Clara Ma, Yacine Jernite, Julien
  Plu, Canwen Xu, Teven Le~Scao, Sylvain Gugger, and 3 others. 2020.
\newblock \href {https://doi.org/10.18653/v1/2020.emnlp-demos.6}
  {{Transformers: State-of-the-Art Natural Language Processing}}.
\newblock In \emph{{Proceedings of the 2020 Conference on Empirical Methods in
  Natural Language Processing: System Demonstrations}}, pages 38--45.
  Association for Computational Linguistics.

\bibitem[{Wright and Ziegler(2017)}]{wright2017ranger}
Marvin~N. Wright and Andreas Ziegler. 2017.
\newblock \href {https://doi.org/10.18637/jss.v077.i01} {{ranger: A Fast
  Implementation of Random Forests for High Dimensional Data in C++ and R}}.
\newblock \emph{Journal of Statistical Software}, 77(1):1–17.

\bibitem[{Yang et~al.(2025)Yang, Li, Yang, Zhang, Hui, Zheng, Yu, Gao, Huang,
  Lv, Zheng, Liu, Zhou, Huang, Hu, Ge, Wei, Lin, Tang, Yang, Tu, Zhang, Yang,
  Yang, Zhou, Zhou, Lin, Dang, Bao, Yang, Yu, Deng, Li, Xue, Li, Zhang, Wang,
  Zhu, Men, Gao, Liu, Luo, Li, Tang, Yin, Ren, Wang, Zhang, Ren, Fan, Su,
  Zhang, Zhang, Wan, Liu, Wang, Cui, Zhang, Zhou, and Qiu}]{yang2025qwen3}
An~Yang, Anfeng Li, Baosong Yang, Beichen Zhang, Binyuan Hui, Bo~Zheng, Bowen
  Yu, Chang Gao, Chengen Huang, Chenxu Lv, Chujie Zheng, Dayiheng Liu, Fan
  Zhou, Fei Huang, Feng Hu, Hao Ge, Haoran Wei, Huan Lin, Jialong Tang, and 41
  others. 2025.
\newblock \href {https://doi.org/10.48550/ARXIV.2505.09388} {{Qwen3 Technical
  Report}}.
\newblock \emph{Preprint}, arXiv:2505.09388.

\bibitem[{Yoo et~al.(2003)Yoo, Jette, and Grondona}]{yoo2003slurm}
Andy~B. Yoo, Morris~A. Jette, and Mark Grondona. 2003.
\newblock \href {https://doi.org/10.1007/10968987_3} {\emph{SLURM: Simple Linux
  Utility for Resource Management}}, pages 44--60.
\newblock Springer Berlin Heidelberg.

\bibitem[{Yu et~al.(2024)Yu, Fan, Li, Zhou, Ma, Xian, Hua, He, Jin, Zhang,
  Gandhi, and Ma}]{yu2024large}
Huizi Yu, Lizhou Fan, Lingyao Li, Jiayan Zhou, Zihui Ma, Lu~Xian, Wenyue Hua,
  Sijia He, Mingyu Jin, Yongfeng Zhang, Ashvin Gandhi, and Xin Ma. 2024.
\newblock \href {https://doi.org/10.1007/s41666-024-00171-8} {Large {Language}
  {Models} in {Biomedical} and {Health} {Informatics}: {A} {Review} with
  {Bibliometric} {Analysis}}.
\newblock \emph{Journal of Healthcare Informatics Research}, 8(4):658--711.

\bibitem[{Yun et~al.(2025)Yun, An, Wang, Peng, and Shang}]{yun2025price}
Longfei Yun, Chenyang An, Zilong Wang, Letian Peng, and Jingbo Shang. 2025.
\newblock \href {https://doi.org/10.18653/v1/2025.findings-emnlp.836} {The
  price of format: Diversity collapse in llms}.
\newblock In \emph{Findings of the Association for Computational Linguistics:
  EMNLP 2025}, pages 15454--15468. Association for Computational Linguistics.

\bibitem[{Zhang et~al.(2019)Zhang, Kishore, Wu, Weinberger, and
  Artzi}]{zhang2019bertscore}
Tianyi Zhang, Varsha Kishore, Felix Wu, Kilian~Q. Weinberger, and Yoav Artzi.
  2019.
\newblock \href {https://doi.org/10.48550/arXiv.1904.09675} {{BERTScore}:
  {Evaluating} {Text} {Generation} with {BERT}}.
\newblock \emph{Preprint}, arXiv:1904.09675.
\newblock ArXiv:1904.09675 [cs].

\bibitem[{Zhou et~al.(2023)Zhou, Ringeval, and Portet}]{zhou2023survey}
Yongxin Zhou, Fabien Ringeval, and François Portet. 2023.
\newblock \href {https://doi.org/10.18653/v1/2023.clinicalnlp-1.48} {A {Survey}
  of {Evaluation} {Methods} of {Generated} {Medical} {Textual} {Reports}}.
\newblock In \emph{Proceedings of the 5th {Clinical} {Natural} {Language}
  {Processing} {Workshop}}, pages 447--459, Toronto, Canada. Association for
  Computational Linguistics.

\bibitem[{Zhu and Bhat(2020)}]{zhu2020gruen}
Wanzheng Zhu and Suma Bhat. 2020.
\newblock \href {https://doi.org/10.18653/v1/2020.findings-emnlp.9} {{GRUEN}
  for {Evaluating} {Linguistic} {Quality} of {Generated} {Text}}.
\newblock In \emph{Findings of the {Association} for {Computational}
  {Linguistics}: {EMNLP} 2020}, pages 94--108, Online. Association for
  Computational Linguistics.

\end{thebibliography}

\clearpage
\appendix
\onecolumn
\section{List of assessed LLMs}
\label{appendix:models}
Table~\ref{tab:models_generation} shows the assessed LLMs, their parameter size, country of origin, their post-training focus (biomedical or general usage), and the number of valid outputs included in our analyses.

\begingroup
\footnotesize
\setlength{\tabcolsep}{2pt}

\setlength{\LTcapwidth}{%
  \dimexpr 14.30cm + 12\tabcolsep\relax
}
\setlength{\LTleft}{0pt plus 1fill}
\setlength{\LTright}{0pt plus 1fill}
\renewcommand{\arraystretch}{1.12}

\begin{longtable}{
  @{}
  L{2.90cm}
  C{1.75cm}
  L{1.55cm}
  L{3.00cm}
  L{1.55cm}
  R{1.60cm}
  R{1.95cm}
  @{}
}

\toprule
\textbf{Model}
& \textbf{Parameter size}
& \textbf{Origin}
& \textbf{Citation}
& \textbf{Post-training}
& \shortstack{\textbf{$n$ valid}\\\textbf{prompts}}
& \shortstack{\textbf{$n$ valid}\\\textbf{completions}} \\
\midrule
\endfirsthead

\multicolumn{7}{l}{Continued from the previous page}\\
\toprule
\textbf{Model}
& \textbf{Parameter size}
& \textbf{Origin}
& \textbf{Citation}
& \textbf{Post-training}
& \shortstack{\textbf{$n$ valid}\\\textbf{prompts}}
& \shortstack{\textbf{$n$ valid}\\\textbf{completions}} \\
\midrule
\endhead

\multicolumn{7}{r}{Continued on the next page}\\
\endfoot

\endlastfoot

Apertus
& 8 B
& Switzerland
& \citet{hernandezcano2026apertus}
& general
& 269936
& 227521 \\

Apertus
& 70 B
& Switzerland
& \citet{hernandezcano2026apertus}
& general
& 246613
& 226644 \\

BioMistral
& 7 B
& France
& \citet{labrak2024biomistral}
& biomedical
& 269986
& 172943 \\

BioGPT
& 1.5 B
& USA
& \citet{luo2022biogpta}
& biomedical
& --
& \textbf{270000} \\

Croissant LLM
& 1 B
& EU
& \citet{faysse2025croissantllm}
& general
& 269992
& 42255 \\

Fietje 2
& 3 B
& Netherlands
& \citet{vanroy2024fietje}
& general
& 247692
& 107305 \\

Gemma 3
& 1 B
& USA
& \citet{gemma_2025}
& general
& 267951
& 90395 \\

Gemma 3
& 12 B
& USA
& \citet{gemma_2025}
& general
& \textbf{270000}
& 259522 \\

Gemma 3
& 27 B
& USA
& \citet{gemma_2025}
& general
& \textbf{270000}
& 251845 \\

GPT OSS
& 20 B
& USA
& \citet{openai2025gpt}
& general
& 269970
& 34561 \\

GPT OSS
& 120 B
& USA
& \citet{openai2025gpt}
& general
& 267170
& 39898 \\

GPT SW 3
& 1.3 B
& Sweden
& \citet{ekgren-etal-2024-gpt}
& general
& 269096
& 35561 \\

GPT SW 3
& 6.7 B
& Sweden
& \citet{ekgren-etal-2024-gpt}
& general 
& 261682
& 55292 \\

LLaMa 3 Med42
& 70 B
& UAE
& \citet{christophe2024med42}
& biomedical
& \textbf{270000}
& 218148 \\

LLaMa 3.3
& 70 B
& USA
& \citet{grattafiori2024llama}
& general
& 270000
& \textbf{259896} \\

LLaMmlein
& 1 B
& Germany
& \citet{pfister-etal-2025-llammlein}
& general
& 267620
& 17144 \\

LLaMmlein
& 7 B
& Germany
& \citet{pfister-etal-2025-llammlein}
& general
& 263007
& 29744 \\

Medgemma
& 4 B
& USA
& \citet{sellergren2025medgemma}
& biomedical
& 269470
& 216342 \\

Medgemma
& 27 B
& USA
& \citet{sellergren2025medgemma}
& biomedical
& 269998
& 255136 \\

Minerva
& 7 B
& Italy
& \citet{orlando-etal-2024-minerva}
& general
& 269950
& 105429 \\

Minilingua
& 1 B
& EU
& \citet{aksenova2025minilingua}
& general
& 269346
& 62518 \\

Ministral 3
& 8 B
& France
& \citet{liu2026ministral}
& general
& 269879
& 183767 \\

Ministral 3
& 14 B
& France
& \citet{liu2026ministral}
& general
& 269869
& 213752 \\

PLLuM (LLaMa 3.1)
& 8 B
& Poland
& \citet{kocon2025pllum}
& general
& 269991
& 163596 \\

PLLuM (LLaMa 3.1)
& 70 B
& Poland
& \citet{kocon2025pllum}
& general
& 270000
& 253946 \\

PLLuM (Mistral Nemo)
& 12 B
& Poland
& \citet{kocon2025pllum}
& general
& 267664
& 188508 \\

PLLuM-NC (Mistral Nemo)
& 12 B
& Poland
& \citet{kocon2025pllum}
& general
& 267471
& 188808 \\

PLLuM (Mixtral)
& 47 B
& Poland
& \citet{kocon2025pllum}
& general
& \textbf{270000}
& 233960 \\

RoGemma
& 7 B
& Romania
& \citet{masala2024vorbesti}
& general
& 261956
& 156271 \\

RoGemma 2
& 9 B
& Romania
& \citet{masala2024vorbesti}
& general
& 235441
& 199234 \\

RoLLaMa 2
& 7 B
& Romania
& \citet{masala2024vorbesti}
& general
& 255741
& 71437 \\

RoLLaMa 3
& 8 B
& Romania
& \citet{masala2024vorbesti}
& general
& 269981
& 198979 \\

RoLLaMa 3.1
& 8 B
& Romania
& \citet{masala2024vorbesti}
& general
& 269989
& 187917 \\

RoMistral
& 7 B
& Romania
& \citet{masala2024vorbesti}
& general
& 222084
& 187917 \\

Qwen 3 Next
& 80 B
& China
& \citet{yang2025qwen3}
& general
& 269845
& 256968 \\

Salamandra
& 2 B
& Spain
& \citet{gonzalezagirre2025salamandra}
& general
& 269239
& 87731 \\

Salamandra
& 7 B
& Spain
& \citet{gonzalezagirre2025salamandra}
& general
& 254793
& 183177 \\

\bottomrule

\caption{Models used for generation, their parameter sizes, countries or
regions of origin, references, post-training targets, and numbers of valid
prompts and completions.}
\label{tab:models_generation}\\

\end{longtable}
\endgroup

\clearpage
\twocolumn

\section{Prompts}
\label{appendix:prompt}
This section displays the prompts we used for both generation settings, B.1 for the completion setting and B.2 for the prompt-based setting. Possible values for the two variables in B.1 and B.2 are are shown in B.1.1 and B.2.1, respectively. Note that \textit{BioGPT} was only leveraged in the completion setting and no prompt was used, respecting the model specifics.

\begin{promptbox}{Prompt B.1: Completion-based Generation Prompt}
You are doing a text completion task for a {language} biomedical sentence.  Given a truncated sentence prefix, produce one coherent full sentence that could plausibly be the original. The length of the truncated sentence is exactly one third of the original sentence length.

Please, follow these rules during completion:
- Output exactly ONE sentence.
- The output must start with the truncated text VERBATIM (character-for-character).
- Keep STYLE consistent with the domain (biomedical) and language ({language}).
- Keep the continuation REALISTIC.
- End with a single PERIOD.
- Output ONLY the completed sentence.

Now complete:
Truncated: {truncated}
Completed:
\end{promptbox}

\begin{promptbox}{Variable Sets B.1.1: Potential values of the variables in Prompt B.1}
language = {"Dutch", "English", "French", "German", "Italian", "Polish", "Romanian", "Spanish", "Swedish"}
\end{promptbox}

\begin{promptbox}{Prompt B.2: Prompt-based Generation Prompt}
Generate one realistic {language} sentence from the {source} domain.
The sentence should resemble formal biomedical or regulatory medical prose found in official documents from the European Medicines Agency (EMA).
Rules:
- Output exactly one sentence.
- Use {language}.
- Keep the style realistic for the biomedical domain.
- Do not add explanations, labels, translations, bullet points, or quotation marks.
- End with sentence-final punctuation.
Sentence:"""
\end{promptbox}

\begin{promptbox}{Variable Sets B.2.1: Potential values of the variables in Prompt B.2}
language = {"Dutch", "English", "French", "German", "Italian", "Polish", "Romanian", "Spanish", "Swedish"}
\end{promptbox}

\section{Hyperparameter Settings \& Runtime Details}
\label{appendix:runtime}
Model inference used batched decoding on NVIDIA A40 GPUs. In the text-completion setting, all models used four GPUs. In the prompt-based setting, Slurm jobs \cite{yoo2003slurm} allocated one GPU to small models ($\leq 4$B parameters), two GPUs to medium-sized models ($>4$B and $\leq 9$B), and four GPUs to large models ($>9$B). Across both settings, decoding used nucleus sampling ($\texttt{temperature}=1.0$, $\texttt{top\_p}=.9$), with between 1 and 96 newly generated tokens and a maximum sequence length of 1,024 tokens. Most models were served with \textsc{vLLM} \cite{kwon2023efficient}; \textit{BioGPT Large} was instead run with Hugging Face Transformers \cite{wolf2020transformers}. For text completion, the \textsc{vLLM}-served models used batches of 64 and stopped at a newline or sentence-final punctuation, whereas BioGPT-Large used batches of 32 and generated until its end-of-sequence token or the maximum generation length. \textit{BioGPT} was inferenced using nucleus sampling with \(p=.9\) and a temperature of \(1.0\), generating at most 96 new tokens. The Slurm-based prompt-generation pipeline used automatic precision selection and processed up to 512 prompts per batch, reduced to 64 for large or mixture-of-experts models. Inference using \textsc{vLLM} required $\approx 144$ hours of wall-clock time, corresponding to $576$ GPU-hours in the completion setting. In the prompt-based setting, small models ran on average three hours on one GPU, medium models five hours on two GPUs, and large models 12 hours on four GPUs, corresponding to about $413$ GPU-hours.

\section{Authentic Sublanguage Divergence}
\label{appendix:authentic-divergence}

\subsection{Univariate Feature Distinction}
\label{appendix:authentic-divergence:clusters}

Table~\ref{tab:per-language-clusters} reports the feature clusters identified separately for each language. We retain clusters whose winning feature, i.e., the feature with the highest score within the cluster, has a Benjamini--Hochberg-corrected $p$-value below $.05$. The winning feature is highlighted in bold, while the final column lists the complete cluster membership.

In total, 46 significant clusters were identified across the eight languages, with winner $q$-values ranging from .016 to .047. Spanish produced the largest number of clusters ($n=8$), followed by French and German ($n=7$ each), English and Polish ($n=6$ each), Italian ($n=5$), Swedish ($n=4$), and Romanian ($n=3$). Dutch did not produce any clusters due to no feature reaching the threshold. Seventeen clusters were singletons, whereas the remaining 29 contained between two and nine features. Across all languages, the clusters comprised 135 feature-cluster occurrences.

All retained clusters showed the same direction, with higher values in the general-language data than in the biomedical data. Several structures recurred across languages. Most notably, \texttt{a\_stopword\_pw} formed a singleton cluster in six languages. The same six-member pronoun cluster occurred in English, French, and Polish, while the same six-member cluster combining stopword and type-token-ratio features occurred in French, Spanish, and Italian. Recurrent pairs were also observed for corrected and root-based punctuation variation and for corrected and root-based verb variation. The winning feature sometimes differed between languages even when cluster membership was identical, indicating that the winner should be understood as the strongest language-specific representative of a shared feature complex.

To identify cross-lingual regularities in domain-shift patterns, we
represented each within-language cluster by its set of member features and
compared clusters from different languages using Jaccard similarity,
\[
J(A,B)=\frac{|A\cap B|}{|A\cup B|}.
\]
We constructed a threshold graph in which vertices represented
within-language clusters and edges connected clusters from different
languages when \(J(A,B)\geq .8\). Connected components of this graph were
treated as cross-lingual meta-clusters, and we retained only components spanning
at least two languages.

This procedure identified six cross-lingual meta-clusters
(Table~\ref{tab:meta-clusters-jacc08}). The most widely shared pattern concerned word-normalized
stop-word frequency and occurred in six languages. A pronoun-related
cluster occurred in four languages. Four further meta-clusters occurred
in three languages each: one involving verb variation, one combining
stop-word frequency with lexical diversity, and two representing distinct
forms of punctuation variation. Romanian did not participate in any
meta-cluster under the selected thresholds.

\begin{table}[htb]
\centering
\small
\setlength{\tabcolsep}{4pt}
\renewcommand{\arraystretch}{1.05}

\begin{tabularx}{\linewidth}{@{}l X c X@{}}
\toprule
\textbf{ID}
& \textbf{Linguistic topic}
& \textbf{\# languages}
& \textbf{Languages} \\
\midrule
MC1 & Word-normalized stop-word frequency
    & 6 & de, es, fr, it, pl, sv \\

MC2 & Pronoun frequency, inventory, and variation
    & 4 & en, fr, pl, sv \\

MC3 & Verb distributional variation
    & 3 & de, en, sv \\

MC4 & Stop-word frequency and lexical diversity
    & 3 & es, fr, it \\

MC5 & Punctuation variation
    & 3 & es, fr, pl \\

MC6 & Punctuation distributional variation
    & 3 & de, es, fr \\
\bottomrule
\end{tabularx}

\caption{Cross-lingual meta-clusters formed at a Jaccard-similarity
threshold of \(J\geq .80\) and retained when spanning at least two
languages. Topic labels are summaries of the constituent
feature clusters.}
\label{tab:meta-clusters-jacc08}
\end{table}

\begin{figure}[htbp]
    \centering
    \includegraphics[width=\linewidth]{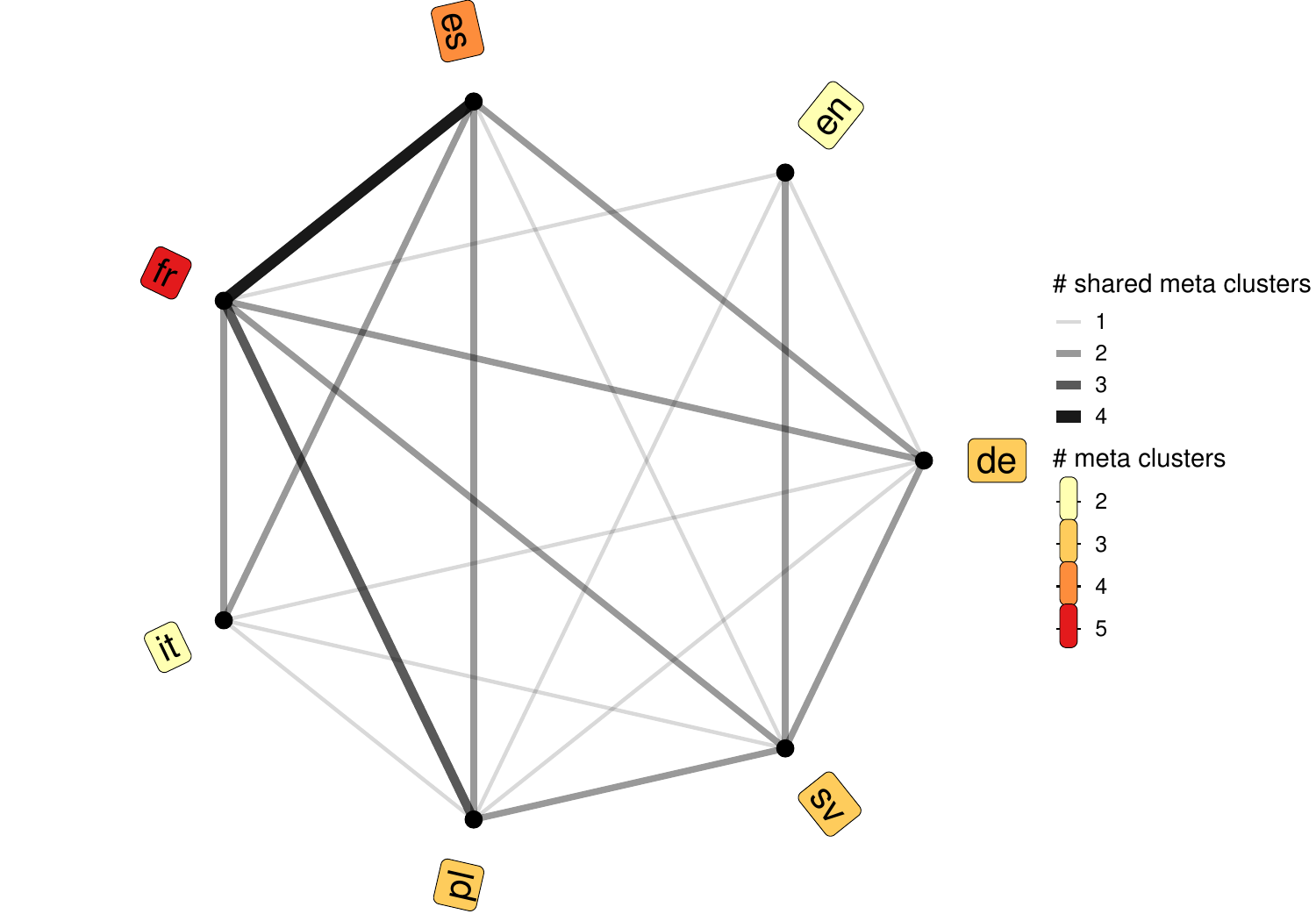}
    \caption{Language-level projection of the six cross-lingual meta-clusters
retained at \(J\geq .80\). Language-label fill indicates the number of
meta-clusters in which each language participates. Edge width and shade
indicate the number of meta-clusters shared by each language pair.}
    \label{fig:shared_meta_clusters}
\end{figure}

Figure~\ref{fig:shared_meta_clusters} presents the language-level
projection of the six retained meta-clusters. French participates in the
largest number of meta-clusters (\(N=5\)), followed by Spanish (\(N=4\)).
German, Polish, and Swedish participate in three meta-clusters each,
whereas English and Italian participate in two each. These counts indicate
that a larger number of the domain-shift patterns observed in French and
Spanish recur in other languages under the selected similarity threshold.

The largest pairwise overlap occurs between French and Spanish
(\(N=4\)), followed by French and Polish (\(N=3\)). Among the participating
languages, English has the smallest set of cross-lingual connections. It is
connected to Swedish through two meta-clusters and to German, French, and
Polish through one meta-cluster each.

\onecolumn

\begingroup
\footnotesize
\setlength{\tabcolsep}{2pt}
\setlength{\LTcapwidth}{%
  \dimexpr 14.30cm + 12\tabcolsep\relax
}
\setlength{\LTleft}{0pt plus 1fill}
\setlength{\LTright}{0pt plus 1fill}
\renewcommand{\arraystretch}{1.12}

\begin{longtable}{
  @{}
  C{0.85cm}
  C{1.05cm}
  L{3.45cm}
  R{0.9cm}
  R{0.35cm}
  L{5.10cm}
  L{3.00cm}
  @{}
}

\toprule
Lang. & Cluster & Winning feature & Adj. $p$ & $n$ &
Cluster members & Interpretative topic \\
\midrule
\endfirsthead

\multicolumn{7}{l}{Continued from the previous page}\\
\toprule
Lang. & Cluster & Winning feature & Adj. $p$ & $n$ &
Cluster members & Interpretative topic \\
\midrule
\endhead

\multicolumn{7}{r}{Continued on the next page}\\
\endfoot

\endlastfoot

en & 1 & \winner{a\_subtlex\_us\_zipf\_ps} & .0164 & 9 &
\feat{a\_stopword\_ps}, \winner{a\_subtlex\_us\_zipf\_ps},
\feat{corr\_ttr}, \feat{corr\_ttr\_no\_lem}, \feat{root\_ttr},
\feat{root\_ttr\_no\_lem}, \feat{t\_stopword},
\feat{t\_subtlex\_us\_zipf}, \feat{t\_uword} &
Lexical diversity, function words, and lexical frequency \\

en & 2 & \winner{n\_upron} & .0164 & 6 &
\feat{a\_pron\_ps}, \feat{corr\_pron\_var}, \feat{n\_pron},
\winner{n\_upron}, \feat{root\_pron\_var}, \feat{simp\_pron\_var} &
Pronoun frequency, inventory, and variation \\

en & 3 & \winner{a\_det\_ps} & .0164 & 2 &
\winner{a\_det\_ps}, \feat{n\_det} &
Determiner frequency \\

en & 4 & \winner{a\_subtlex\_us\_zipf\_pw} & .0164 & 2 &
\feat{a\_stopword\_pw}, \winner{a\_subtlex\_us\_zipf\_pw} &
Word-level function-word and lexical frequency \\

en & 5 & \winner{corr\_verb\_var} & .0164 & 2 &
\winner{corr\_verb\_var}, \feat{root\_verb\_var} &
Verb distributional variation \\

en & 6 & \winner{root\_det\_var} & .0164 & 2 &
\feat{corr\_det\_var}, \winner{root\_det\_var} &
Determiner distributional variation \\

\midrule

fr & 1 & \winner{a\_stopword\_pw} & .0186 & 1 &
\winner{a\_stopword\_pw} &
Word-normalized function-word frequency \\

fr & 2 & \winner{simp\_punct\_var} & .0186 & 1 &
\winner{simp\_punct\_var} &
Punctuation variation \\

fr & 3 & \winner{root\_punct\_var} & .0186 & 2 &
\feat{corr\_punct\_var}, \winner{root\_punct\_var} &
Punctuation distributional variation \\

fr & 4 & \winner{a\_pron\_ps} & .0186 & 6 &
\winner{a\_pron\_ps}, \feat{corr\_pron\_var}, \feat{n\_pron},
\feat{n\_upron}, \feat{root\_pron\_var}, \feat{simp\_pron\_var} &
Pronoun frequency, inventory, and variation \\

fr & 5 & \winner{a\_stopword\_ps} & .0186 & 6 &
\winner{a\_stopword\_ps}, \feat{corr\_ttr}, \feat{corr\_ttr\_no\_lem},
\feat{root\_ttr}, \feat{root\_ttr\_no\_lem}, \feat{t\_stopword} &
Lexical diversity and function-word frequency \\

fr & 6 & \winner{simp\_det\_var} & .0186 & 1 &
\winner{simp\_det\_var} &
Determiner variation \\

fr & 7 & \winner{n\_udet} & .0470 & 2 &
\winner{n\_udet}, \feat{root\_det\_var} &
Determiner inventory and variation \\

\midrule

es & 1 & \winner{simp\_verb\_var} & .0195 & 4 &
\feat{corr\_verb\_var}, \feat{n\_uverb}, \feat{root\_verb\_var},
\winner{simp\_verb\_var} &
Verb inventory and variation \\

es & 2 & \winner{a\_stopword\_pw} & .0195 & 1 &
\winner{a\_stopword\_pw} &
Word-normalized function-word frequency \\

es & 3 & \winner{a\_stopword\_ps} & .0195 & 6 &
\winner{a\_stopword\_ps}, \feat{corr\_ttr}, \feat{corr\_ttr\_no\_lem},
\feat{root\_ttr}, \feat{root\_ttr\_no\_lem}, \feat{t\_stopword} &
Lexical diversity and function-word frequency \\

es & 4 & \winner{n\_udet} & .0195 & 4 &
\feat{corr\_det\_var}, \winner{n\_udet}, \feat{root\_det\_var},
\feat{simp\_det\_var} &
Determiner inventory and variation \\

es & 5 & \winner{root\_punct\_var} & .0195 & 2 &
\feat{corr\_punct\_var}, \winner{root\_punct\_var} &
Punctuation distributional variation \\

es & 6 & \winner{simp\_punct\_var} & .0195 & 1 &
\winner{simp\_punct\_var} &
Punctuation variation \\

es & 7 & \winner{n\_pron} & .0195 & 3 &
\feat{a\_pron\_ps}, \winner{n\_pron}, \feat{n\_upron} &
Pronoun frequency and inventory \\

es & 8 & \winner{a\_det\_pw} & .0195 & 1 &
\winner{a\_det\_pw} &
Word-normalized determiner frequency \\

\midrule

pl & 1 & \winner{root\_verb\_var} & .0203 & 6 &
\feat{a\_verb\_ps}, \feat{corr\_verb\_var}, \feat{n\_uverb},
\feat{n\_verb}, \winner{root\_verb\_var}, \feat{simp\_verb\_var} &
Verb frequency, inventory, and variation \\

pl & 2 & \winner{n\_upron} & .0203 & 6 &
\feat{a\_pron\_ps}, \feat{corr\_pron\_var}, \feat{n\_pron},
\winner{n\_upron}, \feat{root\_pron\_var}, \feat{simp\_pron\_var} &
Pronoun frequency, inventory, and variation \\

pl & 3 & \winner{simp\_punct\_var} & .0203 & 1 &
\winner{simp\_punct\_var} &
Punctuation variation \\

pl & 4 & \winner{a\_stopword\_pw} & .0203 & 1 &
\winner{a\_stopword\_pw} &
Word-normalized function-word frequency \\

pl & 5 & \winner{simp\_adp\_var} & .0203 & 1 &
\winner{simp\_adp\_var} &
Adposition variation \\

pl & 6 & \winner{root\_adp\_var} & .0203 & 2 &
\feat{corr\_adp\_var}, \winner{root\_adp\_var} &
Adposition distributional variation \\

\midrule

it & 1 & \winner{t\_stopword} & .0271 & 6 &
\feat{a\_stopword\_ps}, \feat{corr\_ttr}, \feat{corr\_ttr\_no\_lem},
\feat{root\_ttr}, \feat{root\_ttr\_no\_lem}, \winner{t\_stopword} &
Lexical diversity and function-word frequency \\

it & 2 & \winner{a\_stopword\_pw} & .0271 & 1 &
\winner{a\_stopword\_pw} &
Word-normalized function-word frequency \\

it & 3 & \winner{root\_pron\_var} & .0271 & 4 &
\feat{corr\_pron\_var}, \feat{n\_upron}, \winner{root\_pron\_var},
\feat{simp\_pron\_var} &
Pronoun inventory and variation \\

it & 4 & \winner{simp\_det\_var} & .0271 & 2 &
\feat{root\_det\_var}, \winner{simp\_det\_var} &
Determiner variation \\

it & 5 & \winner{n\_uverb} & .0465 & 1 &
\winner{n\_uverb} &
Verb inventory \\

\midrule

sv & 1 & \winner{a\_pron\_pw} & .0296 & 7 &
\feat{a\_pron\_ps}, \winner{a\_pron\_pw}, \feat{corr\_pron\_var},
\feat{n\_pron}, \feat{n\_upron}, \feat{root\_pron\_var},
\feat{simp\_pron\_var} &
Pronoun frequency, inventory, and variation \\

sv & 2 & \winner{a\_stopword\_pw} & .0296 & 1 &
\winner{a\_stopword\_pw} &
Word-normalized function-word frequency \\

sv & 3 & \winner{n\_uadv} & .0296 & 1 &
\winner{n\_uadv} &
Adverb inventory \\

sv & 4 & \winner{corr\_verb\_var} & .0296 & 2 &
\winner{corr\_verb\_var}, \feat{root\_verb\_var} &
Verb distributional variation \\

\midrule

ro & 1 & \winner{a\_aux\_ps} & .0311 & 7 &
\winner{a\_aux\_ps}, \feat{a\_aux\_pw}, \feat{corr\_aux\_var},
\feat{n\_aux}, \feat{n\_uaux}, \feat{root\_aux\_var},
\feat{simp\_aux\_var} &
Auxiliary frequency, inventory, and variation \\

ro & 2 & \winner{root\_ttr} & .0311 & 6 &
\feat{a\_stopword\_ps}, \feat{a\_subtlex\_us\_zipf\_ps},
\feat{corr\_ttr}, \feat{corr\_ttr\_no\_lem}, \winner{root\_ttr},
\feat{root\_ttr\_no\_lem} &
Lexical diversity, function words, and lexical frequency \\

ro & 3 & \winner{n\_det} & .0445 & 1 &
\winner{n\_det} &
Determiner frequency \\

\midrule

de & 1 & \winner{root\_verb\_var} & .0346 & 2 &
\feat{corr\_verb\_var}, \winner{root\_verb\_var} &
Verb distributional variation \\

de & 2 & \winner{simp\_verb\_var} & .0346 & 1 &
\winner{simp\_verb\_var} &
Verb variation \\

de & 3 & \winner{a\_stopword\_pw} & .0346 & 1 &
\winner{a\_stopword\_pw} &
Word-normalized function-word frequency \\

de & 4 & \winner{a\_stopword\_ps} & .0346 & 1 &
\winner{a\_stopword\_ps} &
Sentence-normalized function-word frequency \\

de & 5 & \winner{corr\_adv\_var} & .0346 & 5 &
\winner{corr\_adv\_var}, \feat{n\_adv}, \feat{n\_uadv},
\feat{root\_adv\_var}, \feat{simp\_adv\_var} &
Adverb inventory and variation \\

de & 6 & \winner{simp\_pron\_var} & .0346 & 3 &
\feat{corr\_pron\_var}, \feat{root\_pron\_var},
\winner{simp\_pron\_var} &
Pronoun distributional variation \\

de & 7 & \winner{corr\_punct\_var} & .0415 & 2 &
\winner{corr\_punct\_var}, \feat{root\_punct\_var} &
Punctuation distributional variation \\

\bottomrule

\caption{Significant per-language feature clusters.
Only clusters whose winning feature has Benjamini--Hochberg corrected $p<.05$ are included.
The winning feature is shown in bold within the membership list.
The topics summarize the linguistic construct represented
by the cluster members.
All clusters have the direction general $>$ biomedical. Feature names are directly taken from LFTK.}
\label{tab:per-language-clusters}\\

\end{longtable}
\endgroup

\twocolumn

\subsection{Multivariate Domain Discrimination}
\label{appendix:authentic-divergence:multi}
We quantified multivariate domain separability using RF classifiers implemented in \textsc{ranger} \cite{wright2017ranger} in four complementary settings: within-language, language-agnostic, leave-one-language-out (LOLO) prediction, and cross-lingual transfer, in which an RF is trained on one language and evaluated on another. These settings jointly assess whether domain contrasts are detectable within individual languages, robust under multilingual pooling, generalizable to unseen languages, and transferable across specific language pairs. In each scenario, we used probabilistic forests with 500 trees and converted predicted class probabilities to hard labels by selecting the class with the larger predicted probability. Performance was evaluated with balanced accuracy. 

First, in the within-language setting, we trained and evaluated an RF per language using all standardized features based on $k=5$ stratified cross-validation, where folds were assigned within domain.  Mean balanced accuracy ranged from $.850$ for Polish to $.875$ for Swedish, showing consistently successful domain classification performance (Table~\ref{tab:bal-acc-wide}). 

\begin{table*}[t!]
\centering
\begin{tabular}{llccccccccc}
\toprule
Setting & Metric & sv & nl & en & fr & it & es & ro & de & pl \\
\midrule
\multirow{3}{*}{Within}
  & Bal. acc. & \textbf{.875} & .873 & .871 & .871 & .865 & .857 & .854 & .851 & .850 \\
  & SD        & .002          & .003 & .003 & .004 & .002 & .003 & .003 & .001 & .003 \\
  & \# Feat.  & 163            & 156   & 156   & 149   & 163   & 156   & 156   & 156   & 163   \\
\midrule
LOLO
  & Bal. acc. & \textbf{.801} & .792 & .793 & .784 & .782 & .764 & .731 & .756 & .751 \\
\bottomrule
\end{tabular}
\caption{Balanced accuracy in the within-language and leave-one-language-out (LOLO) settings. Within-language results report mean balanced accuracy and standard deviation across folds. LOLO reports a single balanced accuracy per held-out language based on the shared set of 142 features.}
\label{tab:bal-acc-wide}
\end{table*}

Second, we trained a language-agnostic model on the multilingual data. To ensure a common predictor space, we restricted the analysis to the global feature intersection, i.e., the subset of features retained in all languages after preprocessing ($N=142$). Cross-validation again used $k=5$ folds, and stratification was performed jointly by language and domain. That pooled model also performed strongly, reaching a mean balanced accuracy of $.858$ ($\text{SD} = .002$).

Third, we carried out a LOLO evaluation to test generalization to unseen languages. For each held-out language, a pooled random forest was trained on all remaining languages using the global feature intersection and then evaluated on all items of that held-out language. Here, performance dropped relative to both the within-language and pooled settings, with balanced accuracy ranging from $.731$ for Romanian to $.801$ for Swedish (Table~\ref{tab:bal-acc-wide}). Moreover, the ranking of held-out languages was uneven: Swedish, English, and Dutch showed the highest LOLO performance ($.801$, $.793$, and $.792$, respectively), whereas Romanian, Polish, and German were the most difficult targets ($.731$, $.751$, and $.756$). 

\begin{figure}[t!]
    \centering
    \includegraphics[width=\linewidth]{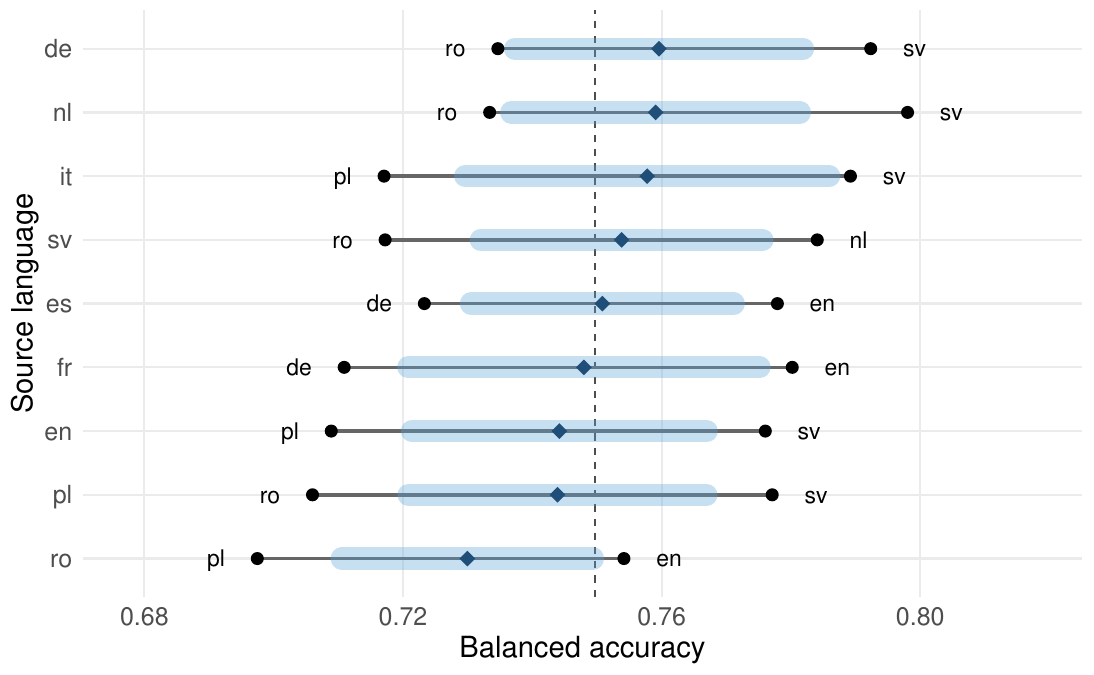}
    \caption{Balanced accuracy range per source language in the RF transfer setting together with the best and worst target languages. Diamonds mark per-language means, blue bands indicate $\pm1$ SD, and the dashed line shows the overall mean across languages.}
    \label{fig:rf_transfer}
\end{figure}

In the fourth transfer setting we trained source-language-specific RFs and evaluated them on target languages in the shared feature space. For each language pair, we trained 30 probabilistic forests on all items from the source language and predicted domain labels for all sentences from the target language. Figure~\ref{fig:rf_transfer} displays the range of balanced accuracy per source language along with the best and worst target languages. It reveals several asymmetries: First, Swedish emerged as the most favorable target language overall, as it was the best transfer target for German, English, Italian, Dutch, and Polish, with scores between $.776$ and $.798$. Conversely, Romanian was frequently the worst target language, yielding the lowest transfer performance for German, Spanish, Dutch, Polish, and Swedish, with balanced accuracies between $.706$ and $.735$. For Romanian as a source language, the worst target was Polish ($.697$), which is also the overall lowest cross-lingual score. The illustration further shows that French, English, Polish, and Romanian remained behind the overall mean balanced accuracy. 

\end{document}